%% file: main.tex
\pdfoutput=1
\documentclass[letterpaper]{article}
\let\origaddcontentsline\addcontentsline
\PassOptionsToPackage{table}{xcolor}
\usepackage[preprint]{aaai2027}
\usepackage[hyphens]{url}
\usepackage{graphicx}
\usepackage{float}
\usepackage{natbib}
\usepackage{caption}
\usepackage{algorithm}
\usepackage{algpseudocode}
\usepackage{newfloat}
\usepackage{listings}
\DeclareCaptionStyle{ruled}{labelfont=normalfont,labelsep=colon,strut=off}
\floatstyle{ruled}
\newfloat{listing}{tb}{lst}{}
\floatname{listing}{Listing}
\usepackage{diagbox}
\usepackage{booktabs}
\usepackage{amsmath,amssymb,amsthm}
\usepackage[table]{xcolor}
\usepackage{siunitx}

\usepackage{microtype}
\usepackage[capitalise]{cleveref}
\usepackage{refcount}
\usepackage{etoolbox}
\newcommand\appref[1]{\pdfstartlink attr{/Border[0 0 0]} goto name{app.\getrefnumber{#1}}\relax\textcolor{blue}{App.~\ref{#1}}\pdfendlink}

\newtheorem{theorem}{Theorem}
\newtheorem{lemma}[theorem]{Lemma}
\newtheorem{proposition}[theorem]{Proposition}
\newtheorem{corollary}[theorem]{Corollary}
\theoremstyle{definition}\newtheorem{definition}[theorem]{Definition}
\theoremstyle{remark}\newtheorem{remark}[theorem]{Remark}

\newcommand{\V}{\mathcal{V}}
\newcommand{\Vt}{\mathcal{V}_{\!t}}
\newcommand{\Vs}{\mathcal{V}_{\!s}}
\newcommand{\A}{\mathcal{A}}
\newcommand{\M}{\mathcal{M}}
\newcommand{\tok}{\mathrm{enc}}
\newcommand{\dec}{\mathrm{dec}}
\newcommand{\fire}{\mathrm{fire}}
\newcommand{\Dem}{\mathrm{Dem}}
\newcommand{\Rem}{\mathrm{Rem}}
\newcommand{\ep}{\vec{e}\,'}
\newcommand{\evecj}[1]{\vec{e}\,^{(#1)}}

\title{Improved Cross Tokenizer Distillation via Sequence Alignment Maximization}

\usepackage{subfigure}

\author{
    Mohd Abbas Zaidi\textsuperscript{\rm 1}\equalcontrib,
    Anshumann\textsuperscript{\rm 1}\equalcontrib,
    Akhil Kedia\textsuperscript{\rm 2}\thanks{Work done while at Samsung Research.},
    Dong Shin\textsuperscript{\rm 1},
    Kangwook Lee\textsuperscript{\rm 1},
    Joohyung Lee\textsuperscript{\rm 1}
}

\affiliations{
    \textsuperscript{\rm 1}Samsung Research, Seoul, South Korea\\
    \textsuperscript{\rm 2}Epic Games, London, United Kingdom\\
    \{abbas.zaidi, anshu.mann\}@samsung.com
}

\begin{document}

\maketitle

\begin{abstract}
Strong open-source LLMs are now widely available, creating demand for efficient, scalable cross-tokenizer knowledge distillation (CTKD). However, the effectiveness of cross-tokenizer distillation is fundamentally bottlenecked by alignment between teacher and student tokenizers. In this work, we develop a method to improve sequence alignment between models by selectively reducing their vocabularies. The key insight is identifying \emph{exposure-closure}, a structural property of the token deletion set of BPE tokenizers that ensures training-free, efficient and lossless probability transfer from the original tokenizer space to the reduced space. For a given heterogeneous model pair, we search for high-alignment vocabularies in the \emph{exposure-closed} reduction space. Our method improves pairwise sequence alignment by $57$ percentage points on Gemma4, Phi4 and Qwen3.5 models. Improved sequence alignment boosts the effectiveness of CTKD methods. On Gemma4-E2B $\to$ Qwen3.5-0.8B multilingual skill transfer, our CTKD approach beats baseline CTKD methods by a $2.1:1$ win/loss ratio. These downstream distillation gains transfer well to other student families (Gemma4-E2B $\to$ Granite-4.0-1B-Base) and larger scales (Gemma4-12B $\to$ Qwen3.5-4B).
\end{abstract}

\input{sections/tables}

\input{sections/intro}
\input{sections/background}

\input{sections/related_work}

\input{sections/theory}

\input{sections/method}

\input{sections/results}

\section{Conclusion}

Knowledge transfer in cross-tokenizer distillation is fundamentally bottlenecked by sequence alignment between models. We increase sequence alignment using theoretically guided vocabulary search in the domain where efficient probability transfer remains possible, achieving an average improvement of $57$ percentage points across three model families. On multilingual knowledge transfer, improved alignment directly improves CTKD performance, beating baselines with a $2.1:1$ win/loss ratio, and these gains carry over to a different student family and to larger models.

% Critically, this requires no teacher modifications or retraining—only vocabulary reduction at training time. 

% Models deploy in their original vocabulary space for full compatibility. 

% The method is orthogonal to existing CTKD losses and provides a toolkit for addressing vocabulary mismatches in multilingual and cross-model transfer.

% Knowledge transfer in Cross-Tokenizer Distillation is heavily bottle-necked by the alignment between models. Prior works which increase alignment between models for Cross-Tokenizer Distillation do so using expensive methods such as byte-level reduction which make them inapplicable to large-scale training. In this work, we align models in a controllable fashion by selectively removing merges from the vocabulary. In doing so, we maintain \emph{exposure-closure}, a structural property that guarantees efficient, lossless probability transfer to vocabulary reduction. On Gemma4-E2B $\to$ Qwen3.5-0.8B distillation across eleven low-resource languages, our method increases alignment from $36\%$ to $89\%$, and improves LLM-as-judge scores by $0.36$ points with a $2.1:1$ win/loss ratio, and requires no teacher modifications or retraining. The approach composes naturally with existing CTKD losses, and provides a general toolkit for addressing vocabulary mismatches in multilingual model transfer.

\bibliography{aaai2027}

% =====================================================================
% Appendix (single column)
% =====================================================================
\clearpage
\onecolumn
\appendix
\setcounter{secnumdepth}{3}
% aaai2027.sty implements \subsubsection with the subparagraph counter;
% number it as X.Y.Z and reset it with each subsection.
\counterwithin*{subparagraph}{subsection}
\renewcommand{\thesubparagraph}{\thesubsection.\arabic{subparagraph}}
\sisetup{round-mode = none}
\raggedbottom

\begin{center}
{\LARGE\bfseries Appendix}\\[0.5em]
{\large Improved Cross Tokenizer Distillation via Sequence Alignment Maximization}
\end{center}
\vspace{1em}

\noindent This appendix contains detailed proofs, the experimental configurations required for reproducibility, and additional theoretical and empirical results referenced in the main paper.

% Supplementary index (only supplementary sections are written to the .toc)
\makeatletter
% Clickable index without hyperref (forbidden by aaai2027.sty): every toc
% entry gets a pdfTeX named destination at its heading and a link in the index.
\newcounter{supptoc}
\newcommand\supptoclink[2]{\pdfstartlink attr{/Border[0 0 0]} goto name{supptoc.#1}\relax\textcolor{blue}{#2}\pdfendlink}
\def\supp@acl#1#2#3{\origaddcontentsline{toc}{#2}{\protect\supptoclink{#1}{#3}}}
\renewcommand\addcontentsline[3]{%
  \def\supp@tmpa{#1}\def\supp@tmpb{toc}%
  \ifx\supp@tmpa\supp@tmpb
    \stepcounter{supptoc}%
    \pdfdest name{supptoc.\the\value{supptoc}} xyz\relax
    \ifcsname the#2\endcsname\ifnum\csname c@#2\endcsname>0
      \edef\supp@num{\csname the#2\endcsname}%
      \pdfdest name{app.\supp@num} xyz\relax
    \fi\fi
    \edef\supp@n{\the\value{supptoc}}%
    \expandafter\supp@acl\expandafter{\supp@n}{#2}{#3}%
  \else
    \origaddcontentsline{#1}{#2}{#3}%
  \fi}
% aaai2027.sty typesets \subsubsection with the subparagraph counter
\renewcommand*\l@subparagraph{\@dottedtocline{3}{3.8em}{3.2em}}
\makeatother
\setcounter{tocdepth}{3}
\tableofcontents
\clearpage
% Looser line spacing for the single-column appendix body (setspace is forbidden
% by aaai2027.sty); tables and algorithms keep normal spacing.
\linespread{1.25}\selectfont
\setlength{\parskip}{0.4em plus 0.1em}
\AtBeginEnvironment{table}{\linespread{1}\selectfont}
\AtBeginEnvironment{algorithm}{\linespread{1}\selectfont}

\input{sections/proof}

\input{sections/appendix}

\end{document}

%% file: sections/tables.tex
\newcommand{\tabMainResults}{%
\begin{table}[t]
\begin{center}
\setlength{\tabcolsep}{0.8mm}
\begin{tabular}{lcccccc}
\toprule
    \textbf{Language} & \textbf{Student} & \textbf{SFT} & \textbf{ALM} & \textbf{GOLD} & \textbf{Ours} \\
    \midrule
    Bengali    & 2.06 & 3.33 & 3.02 & 3.12 & \cellcolor{gray!20}\bfseries 3.58 \\
    Burmese    & 1.73 & 2.48 & 2.36 & 2.47 & \cellcolor{gray!20}\bfseries 2.70 \\
    Gujarati   & 1.74 & 3.03 & 2.89 & 2.95 & \cellcolor{gray!20}\bfseries 3.37 \\
    Hindi      & 2.42 & 3.26 & 3.06 & 3.24 & \cellcolor{gray!20}\bfseries 3.79 \\
    Kannada    & 1.70 & 2.75 & 2.52 & 2.67 & \cellcolor{gray!20}\bfseries 2.94 \\
    Malayalam  & 1.64 & 2.85 & 2.68 & 2.95 & \cellcolor{gray!20}\bfseries 3.13 \\
    Marathi    & 1.91 & 3.03 & 2.92 & 3.11 & \cellcolor{gray!20}\bfseries 3.48 \\
    Nepali     & 2.01 & 3.18 & 3.12 & 3.34 & \cellcolor{gray!20}\bfseries 3.83 \\
    Punjabi    & 1.56 & 2.78 & 2.61 & 2.85 & \cellcolor{gray!20}\bfseries 3.01 \\
    Tamil      & 1.84 & 2.79 & 2.97 & 2.83 & \cellcolor{gray!20}\bfseries 3.32 \\
    Telugu     & 1.62 & 2.72 & 2.57 & 2.64 & \cellcolor{gray!20}\bfseries 3.06 \\
    \midrule
    \textbf{Avg (11)} & \bfseries 1.84 & \bfseries 2.93 & \bfseries 2.79 & \bfseries 2.92 & \cellcolor{gray!20}\bfseries 3.30 \\
    \midrule
    \textit{Evaluation std} & $\pm0.01$ & $\pm0.06$ & $\pm0.02$ & $\pm0.03$ & $\pm0.02$ \\
    \bottomrule
\end{tabular}%
\end{center}
\caption{Gemma4-E2B $\to$ Qwen3.5-0.8B distillation: Improvements of our proposed CTKD approach over SFT, ALM, and GOLD using LLM-as-judge scores on Aya eval. \emph{Evaluation std} reports the std-dev across three eval runs.}
\label{tab:main-results}
\end{table}
}

\newcommand{\tabfullInvariance}{%
\begin{table}[t]
\begin{center}
\setlength{\tabcolsep}{0.8mm}
\begin{tabular}{l|cc|cc}
\toprule
    \textbf{Vocabulary} & \multicolumn{2}{c|}{\textbf{Loss}} & \multicolumn{2}{c}{\textbf{Gradient}} \\
     \textbf{(Seq. Alignment)} & $\mathbf{L_\text{stu}}$ & $\mathbf{L_\text{tea}}$ & $\mathbf{\|g\|}$ & $\cos(\mathbf{g_{\V}}, \mathbf{g_{\V'}})$ \\
    \midrule
    Original~($35.9\%$) & $0.641$ & $0.163$ & 6.24 &  - \\
    Reduced~($89.2\%$) & \cellcolor{gray!20}$0.641$ & \cellcolor{gray!20}$0.163$ & \cellcolor{gray!20}6.21 & \cellcolor{gray!20}0.999  \\
    \bottomrule
\end{tabular}%
\end{center}
\caption{Forward pass (per-byte loss) and backward pass (gradients) equivalence on Gemma4 $\to$ Qwen3.5 reduction.}
\label{tab:invariance}
\end{table}
}

% --- LOSSLESSNESS: per-character loss invariant to reduction (step-1, same batch) ---
\newcommand{\tabInvariance}{%
\begin{table}[t]
\begin{center}
\setlength{\tabcolsep}{0.8mm}
\begin{tabular}{lccc}
\toprule
    \textbf{Vocab} & \textbf{Sequence} & \textbf{Student} & \textbf{Teacher} \\
     & \textbf{Alignment} & \textbf{Loss} & \textbf{Loss} \\
    \midrule
    Original     & $36.47\%$ & $0.641$ & $0.163$ \\
    Reduced  & \cellcolor{gray!20}$86.70\%$ & \cellcolor{gray!20}$0.641$ & \cellcolor{gray!20}$0.163$ \\
    \bottomrule
\end{tabular}%
\end{center}
\caption{Cross-Entropy (per-character) Loss remains conserved after `Alignment-Maximizing Vocabulary Search'.}
\label{tab:invariance}
\end{table}
}

\newcommand{\tabGradientMatch}{%
\begin{table}[H]
\begin{center}
\setlength{\tabcolsep}{0.8mm}
\begin{tabular}{lccc}
\toprule
\textbf{Removed (\%)} & $\|g_{\V}\|$ & $\|g_{\V'}\|$ & $\cos(g_{\V},g_{\V'})$ \\
\midrule
20\% & 8.015 & 7.999 & 0.999 \\
80\% & 8.015 & 8.003 & 0.999 \\
\bottomrule
\end{tabular}%
\end{center}
\caption{Gradient robustness to vocabulary reduction. When 20\% or 80\% of vocabulary tokens are removed, gradient magnitude and direction remain nearly identical.}
\label{tab:gradient-match}
\end{table}
}

% --- EFFECT OF ALIGNMENT INCREASE: full vs reduced, for ALM and Cross-Tok ---
\newcommand{\tabAlignmentEffect}{%
\begin{table}[t]
\begin{center}
\setlength{\tabcolsep}{0.8mm}
\begin{tabular}{lcccccc}
\toprule
    & \multicolumn{3}{c}{\textbf{GOLD}} & \multicolumn{3}{c}{\textbf{G-CTKD}} \\
    \cmidrule(lr){2-4} \cmidrule(lr){5-7}
    \textbf{Language} & \textbf{Orig.} & \textbf{Redu.} & \textbf{$\Delta$} & \textbf{Orig.} & \textbf{Redu.} & \textbf{$\Delta$} \\
    \midrule
    Bengali    & 3.12 & \cellcolor{gray!20}3.27 & +0.15 & 3.20 & \cellcolor{gray!20}3.58 & +0.38 \\
    Burmese    & 2.47 & \cellcolor{gray!20}2.56 & +0.09 & 2.61 & \cellcolor{gray!20}2.70 & +0.09 \\
    Gujarati   & 2.95 & \cellcolor{gray!20}3.15 & +0.20 & 3.10 & \cellcolor{gray!20}3.37 & +0.27 \\
    Hindi      & 3.24 & \cellcolor{gray!20}3.31 & +0.07 & 3.69 & \cellcolor{gray!20}3.79 & +0.10 \\
    Kannada    & 2.67 & \cellcolor{gray!20}2.98 & +0.31 & 2.79 & \cellcolor{gray!20}2.94 & +0.15 \\
    Malayalam  & 2.95 & \cellcolor{gray!20}2.88 & -0.07 & 2.98 & \cellcolor{gray!20}3.13 & +0.15 \\
    Marathi    & 3.11 & \cellcolor{gray!20}3.00 & -0.11 & 3.22 & \cellcolor{gray!20}3.48 & +0.26 \\
    Nepali     & 3.34 & \cellcolor{gray!20}3.39 & +0.05 & 3.69 & \cellcolor{gray!20}3.83 & +0.14 \\
    Punjabi    & 2.85 & \cellcolor{gray!20}3.02 & +0.17 & 2.89 & \cellcolor{gray!20}3.01 & +0.12 \\
    Tamil      & 2.83 & \cellcolor{gray!20}3.11 & +0.28 & 3.05 & \cellcolor{gray!20}3.32 & +0.27 \\
    Telugu     & 2.64 & \cellcolor{gray!20}2.86 & +0.22 & 2.82 & \cellcolor{gray!20}3.06 & +0.24 \\
    \midrule
    \textbf{Avg (11)} & \bfseries 2.92 & \cellcolor{gray!20}\bfseries 3.05 & \bfseries +0.13 & \bfseries 3.10 & \cellcolor{gray!20}\bfseries 3.30 & \bfseries +0.20 \\
    \bottomrule
\end{tabular}%
\end{center}
\caption{Effect of the alignment-maximizing vocabulary reduction on two cross-tokenizer methods (GOLD and G-CTKD). For each method we report Aya eval score with the original ({Orig.}) and reduced ({Redu.}) tokenizers.}
\label{tab:align-effect}
\end{table}
}

% --- Sequence alignment before/after the alignment-maximizing search ---
% --- Sequence alignment before/after the alignment-maximizing search ---
\newcommand{\tabAlignmentIncrease}{%
\begin{table}[H]
\begin{center}
\setlength{\tabcolsep}{0.8mm}
\begin{tabular}{l
    S[round-mode=places, round-precision=1]
    S[round-mode=places, round-precision=1]
    c
    S[round-mode=places, round-precision=1]}
\toprule
    & & \multicolumn{2}{c}{\textbf{Reduced \%}} & \\
    \cmidrule(lr){3-4}
    \shortstack[l]{\textbf{Language}\\~} & \shortstack[c]{\textbf{Original \%}\\~} & \shortstack[l]{\textbf{Norm-}\\\textbf{agnostic}} & \shortstack[l]{\textbf{Norm-}\\\textbf{aware}} & \shortstack[c]{\textbf{$\Delta$ \%}\\~} \\
    \midrule
    Bengali    & 23.23 & 66.41 & \cellcolor{gray!20}\bfseries 86.1 & +62.87 \\
    Burmese    & 44.64 & 82.59 & \cellcolor{gray!20}\bfseries 84.7 & +40.06 \\
    Gujarati   & 33.32 & 92.27 & \cellcolor{gray!20}\bfseries 92.3 & +58.98 \\
    Hindi      & 40.10 & 87.74 & \cellcolor{gray!20}\bfseries 90.9 & +50.80 \\
    Kannada    & 34.40 & 87.20 & \cellcolor{gray!20}\bfseries 91.0 & +56.60 \\
    Malayalam  & 30.97 & 87.11 & \cellcolor{gray!20}\bfseries 90.5 & +59.53 \\
    Marathi    & 34.68 & 88.34 & \cellcolor{gray!20}\bfseries 88.3 & +53.62 \\
    Nepali     & 41.15 & 86.22 & \cellcolor{gray!20}\bfseries 86.2 & +45.05 \\
    Punjabi    & 45.62 & 57.82 & \cellcolor{gray!20}\bfseries 87.0 & +41.38 \\
    Tamil      & 30.18 & 91.44 & \cellcolor{gray!20}\bfseries 92.5 & +62.32 \\
    Telugu     & 36.43 & 91.80 & \cellcolor{gray!20}\bfseries 91.8 & +55.37 \\
    \midrule
    \textbf{Total} & \bfseries 35.88 & \bfseries 83.54 & \cellcolor{gray!20}\bfseries 89.2 & \bfseries +53.32 \\
    \bottomrule
\end{tabular}%
\end{center}
\caption{Per language alignment increase on Gemma4 $\to$ Qwen3.5 `Alignment-Maximizing Vocabulary Search'.}
\label{tab:alignment-increase}
\end{table}

}

% --- Main cross-tokenizer distillation result (ghost-token KLD) ---
\newcommand{\tabMainCTK}{%
\begin{table}[t]
\begin{center}
\setlength{\tabcolsep}{0.8mm}
\begin{tabular}{lrrrrr}
\toprule
    \textbf{Language} & \textbf{SFT} & \textbf{Cross-Tok (full)} & \textbf{Cross-Tok (reduced)} & \textbf{$\Delta$} & \textbf{Teacher} \\
    \midrule
    Bengali    & 3.33 & 3.20 & 3.58 & +0.25 & 6.21 \\
    Burmese    & 2.48 & 2.61 & 2.70 & +0.22 & 5.68 \\
    Gujarati   & 3.03 & 3.10 & 3.37 & +0.34 & 5.93 \\
    Hindi      & 3.26 & 3.69 & 3.79 & +0.53 & 6.33 \\
    Kannada    & 2.75 & 2.79 & 2.94 & +0.19 & 5.88 \\
    Malayalam  & 2.85 & 2.98 & 3.13 & +0.28 & 5.76 \\
    Marathi    & 3.03 & 3.22 & 3.48 & +0.45 & 6.02 \\
    Nepali     & 3.18 & 3.69 & 3.83 & +0.65 & 5.94 \\
    Punjabi    & 2.78 & 2.89 & 3.01 & +0.23 & 4.61 \\
    Tamil      & 2.79 & 3.05 & 3.32 & +0.53 & 5.80 \\
    Telugu     & 2.72 & 2.82 & 3.06 & +0.34 & 5.05 \\
    \midrule
    \textbf{Avg (11)} & \bfseries 2.927 & \bfseries 3.094 & \bfseries 3.291 & \bfseries +0.364 & \bfseries 5.75 \\
    \midrule
    \textit{Judge-noise std} & $\pm0.02$ & $\pm0.02$ & $\pm0.03$ & -- & -- \\
    \bottomrule
\end{tabular}%
\end{center}
\caption{Main cross-tokenizer distillation result (Gemma4-E2B $\to$ Qwen3.5-0.8B). \textbf{SFT} is the cross-entropy-only baseline; \textbf{Cross-Tok (full)} distills through the unmodified tokenizers; \textbf{Cross-Tok (reduced)} distills through the reduced tokenizers (no reliable-alignment filter, $\tau=0$). \textbf{Teacher} is the Gemma teacher's own LLM-as-judge score (reference ceiling). All runs use the same teacher and data. Values are LLM-as-judge scores on Aya (out of $7$); $\Delta$ is the gain of the reduced model over SFT. Cells are means over 2--4 judge passes; the final row reports the per-method judge-noise std.}
\label{tab:main-ctk}
\end{table}
}

% --- Vocabulary reduction applied to ALM ---
\newcommand{\tabALMRed}{%
\begin{table}[t]
\begin{center}
\setlength{\tabcolsep}{0.8mm}
\begin{tabular}{lrrr}
\toprule
    \textbf{Language} & \textbf{ALM} & \textbf{ALM (reduced)} & \textbf{$\Delta$} \\
    \midrule
    Bengali    & 2.27 & 2.76 & +0.49 \\
    Burmese    & 1.93 & 2.26 & +0.33 \\
    Gujarati   & 2.43 & 2.82 & +0.39 \\
    Hindi      & 2.53 & 2.84 & +0.31 \\
    Kannada    & 2.06 & 2.39 & +0.33 \\
    Malayalam  & 2.26 & 2.52 & +0.26 \\
    Marathi    & 2.53 & 2.68 & +0.15 \\
    Nepali     & 2.65 & 2.95 & +0.30 \\
    Punjabi    & 2.15 & 2.35 & +0.20 \\
    Tamil      & 2.37 & 2.66 & +0.29 \\
    Telugu     & 2.41 & 2.69 & +0.28 \\
    \midrule
    \textbf{Avg (11)} & \bfseries 2.326 & \bfseries 2.628 & \bfseries +0.302 \\
    \midrule
    \textit{Judge-noise std} & $\pm0.02$ & $\pm0.03$ & -- \\
    \bottomrule
\end{tabular}%
\end{center}
\caption{Effect of vocabulary reduction on Approximate Likelihood Matching (ALM)~\cite{minixhoferuniversal}. \textbf{ALM} uses the full tokenizers ($\tau=100$); \textbf{ALM (reduced)} uses our exposure-closure reduced tokenizers ($\tau=1$); both at the best swept learning rate ($1\mathrm{e}{-4}$). Values are LLM-as-judge scores (out of $7$); $\Delta$ is the gain from reduction. Cells are means over 3 judge passes; the final row reports the per-method judge-noise std.}
\label{tab:alm-red}
\end{table}
}

% --- NFC vs non-NFC alignment ---
\newcommand{\tabNFC}{%
\begin{table}[H]
\begin{center}
\setlength{\tabcolsep}{0.8mm}
\begin{tabular}{lrrr}
\toprule
    \textbf{Language} & \textbf{Norm-aware \%} & \textbf{Norm-agnostic \%} & \textbf{$\Delta$ \%} \\
    \midrule
    Bengali    & 85.49 & 65.91 & +19.58 \\
    Burmese    & 83.96 & 82.34 & +1.62 \\
    Gujarati   & 91.98 & 91.98 & +0.00 \\
    Hindi      & 91.11 & 88.12 & +2.99 \\
    Kannada    & 90.38 & 88.58 & +1.80 \\
    Malayalam  & 90.73 & 89.55 & +1.18 \\
    Marathi    & 87.06 & 87.06 & +0.00 \\
    Nepali     & 86.44 & 86.44 & +0.00 \\
    Punjabi    & 87.41 & 60.82 & +26.59 \\
    Tamil      & 92.46 & 88.78 & +3.68 \\
    Telugu     & 92.03 & 91.99 & +0.04 \\
    \midrule
    \textbf{Total} & \bfseries 86.70 & \bfseries 77.71 & \bfseries +8.99 \\
    \bottomrule
\end{tabular}%
\end{center}
\caption{Effect of normalization-aware matching on alignment. \textbf{Norm-aware} matching (Ours) versus \textbf{Norm-agnostic} matching.}
\label{tab:nfc}
\end{table}
}

\newcommand{\tabDataMix}{%
\begin{table}[H]
\begin{center}
\setlength{\tabcolsep}{0.8mm}
\begin{tabular}{lr}
\toprule
    \textbf{Language} & \textbf{Data Share \%} \\
    \midrule
    Bengali    & 6.15 \\
    Burmese    & 1.96 \\
    Gujarati   & 16.57 \\
    Hindi      & 4.84 \\
    Kannada    & 1.39 \\
    Malayalam  & 7.16 \\
    Marathi    & 14.86 \\
    Nepali     & 16.73 \\
    Punjabi    & 8.13 \\
    Tamil      & 11.83 \\
    Telugu     & 10.36 \\
    \midrule
    \textbf{Total} & \bfseries 100.00 \\
    \bottomrule
\end{tabular}%
\end{center}
\caption{Per-language share of the final training corpus (Gemma4-E2B $\to$ Qwen3.5-0.8B).}
\label{tab:data-mix}
\end{table}
}

% --- Training configuration (appendix) ---
\newcommand{\tabHParams}{%
\begin{table}[t]
\begin{center}
\setlength{\tabcolsep}{0.8mm}
\begin{tabular}{ll}
\toprule
    \textbf{Setting} & \textbf{Value} \\
    \midrule
    % Teacher model            & Gemma-4-E2B-it \\
    % Student model            & Qwen3.5-0.8B \\
    % Teacher / student template & gemma4 / qwen3 (no-think) \\
    % \midrule
    Max sequence length      & 2048 \\
    Epochs                   & 1 \\
    Global batch size        & 256 \\
    Micro batch size         & 1 \\
    Warmup steps             & 30 \\
    Learning rate range      & \{$1\mathrm{e}{-5}$, $3\mathrm{e}{-5}$, $5\mathrm{e}{-5}$, $1\mathrm{e}{-4}$\} \\
    KD weight                & 0.6 \\
    KD temperature           & 1.5 \\
    Validation split         & 0.01 \\
    % \midrule
    % Gradient checkpointing   & enabled (student) \\
    % Pipeline-parallel size   & 1 \\
    % GPUs                     & 8 \\
    Framework                & DeepSpeed \\
    \bottomrule
\end{tabular}%
\end{center}
\caption{Hyperparameter details (Gemma4-E2B $\to$ Qwen3.5-0.8B).}
\label{tab:hparams}
\end{table}
}

% --- ADDITIONAL RESULTS (appendix): Gemma4-E2B -> Granite-4.0-1B-Base alignment ---
\newcommand{\tabGraniteAlignment}{%
\begin{table}[H]
\begin{center}
\setlength{\tabcolsep}{0.8mm}
\begin{tabular}{lccccc}
\toprule
    & \multicolumn{3}{c}{\textbf{Seq. Alignment \%}} & \multicolumn{2}{c}{\textbf{Seq. Length Increase \%}} \\
    \cmidrule(lr){2-4} \cmidrule(lr){5-6}
    \textbf{Language} & \textbf{Original} & \textbf{Reduced} & \textbf{$\Delta$} & \textbf{Student} & \textbf{Teacher} \\
    \midrule
    Arabic     & 17.6 & \cellcolor{gray!20}90.7 & +73.1 & +1.6 & +89.9 \\
    Chinese    & 27.4 & \cellcolor{gray!20}52.9 & +25.5 & +0.8 & +29.2 \\
    Dutch      & 65.1 & \cellcolor{gray!20}84.6 & +19.5 & +1.0 & +14.9 \\
    French     & 62.4 & \cellcolor{gray!20}78.8 & +16.4 & +0.8 & +13.8 \\
    German     & 59.6 & \cellcolor{gray!20}79.8 & +20.2 & +1.2 & +18.1 \\
    Italian    & 59.5 & \cellcolor{gray!20}81.1 & +21.6 & +0.8 & +16.9 \\
    Japanese   & 25.2 & \cellcolor{gray!20}63.9 & +38.7 & +1.1 & +47.9 \\
    Korean     & 28.5 & \cellcolor{gray!20}50.3 & +21.7 & +0.5 & +24.2 \\
    Portuguese & 62.7 & \cellcolor{gray!20}78.5 & +15.8 & +0.8 & +13.1 \\
    Spanish    & 63.2 & \cellcolor{gray!20}78.3 & +15.1 & +0.8 & +12.7 \\
    \midrule
    \textbf{Avg (10)} & \bfseries 47.1 & \cellcolor{gray!20}\bfseries 73.9 & \bfseries +26.8 & \bfseries +0.9 & \bfseries +28.1 \\
    \bottomrule
\end{tabular}%
\end{center}
\caption{Gemma4-E2B $\to$ Granite-4.0-1B-Base: per-language sequence alignment (normalization-aware) and sequence-length increase under the alignment-maximizing reduction.}
\label{tab:granite-alignment}
\end{table}
}

% --- ADDITIONAL RESULTS (appendix): per-language G-CTKD scores, Orig. vs Redu. ---
\newcommand{\tabGraniteScores}{%
\begin{table}[H]
\begin{center}
\setlength{\tabcolsep}{0.8mm}
\begin{tabular}{lccc}
\toprule
    \textbf{Language} & \textbf{Orig.} & \textbf{Redu.} & \textbf{$\Delta$} \\
    \midrule
    Arabic     & 4.20 & \cellcolor{gray!20}4.73 & +0.53 \\
    Chinese    & 4.69 & \cellcolor{gray!20}4.89 & +0.20 \\
    Dutch      & 4.14 & \cellcolor{gray!20}4.84 & +0.70 \\
    French     & 4.70 & \cellcolor{gray!20}5.24 & +0.54 \\
    German     & 4.22 & \cellcolor{gray!20}4.97 & +0.75 \\
    Italian    & 4.28 & \cellcolor{gray!20}4.78 & +0.50 \\
    Japanese   & 4.33 & \cellcolor{gray!20}4.73 & +0.40 \\
    Korean     & 4.20 & \cellcolor{gray!20}4.35 & +0.15 \\
    Portuguese & 4.74 & \cellcolor{gray!20}5.21 & +0.47 \\
    Spanish    & 4.63 & \cellcolor{gray!20}5.11 & +0.48 \\
    \midrule
    \textbf{Avg (10)} & \bfseries 4.41 & \cellcolor{gray!20}\bfseries 4.89 & \bfseries +0.47 \\
    \bottomrule
\end{tabular}%
\end{center}
\caption{Gemma4-E2B $\to$ Granite-4.0-1B-Base: Aya eval LLM-as-judge scores for G-CTKD with the original (Orig.) and reduced (Redu.) tokenizers.}
\label{tab:granite-scores}
\end{table}
}

\newcommand{\tabTwelveBScores}{%
\begin{table}[H]
\begin{center}
\setlength{\tabcolsep}{0.8mm}
\begin{tabular}{lccc}
\toprule
    \textbf{Language} & \textbf{Orig.} & \textbf{Redu.} & \textbf{$\Delta$} \\
    \midrule
    Bengali    & 4.62 & \cellcolor{gray!20}4.75 & +0.13 \\
    Burmese    & 4.09 & \cellcolor{gray!20}4.11 & +0.02 \\
    Gujarati   & 4.83 & \cellcolor{gray!20}5.04 & +0.21 \\
    Hindi      & 5.13 & \cellcolor{gray!20}5.34 & +0.21 \\
    Kannada    & 4.18 & \cellcolor{gray!20}4.53 & +0.35 \\
    Malayalam  & 4.31 & \cellcolor{gray!20}4.53 & +0.22 \\
    Marathi    & 4.72 & \cellcolor{gray!20}4.89 & +0.17 \\
    Nepali     & 5.21 & \cellcolor{gray!20}5.42 & +0.21 \\
    Punjabi    & 4.62 & \cellcolor{gray!20}4.77 & +0.15 \\
    Tamil      & 4.44 & \cellcolor{gray!20}4.80 & +0.36 \\
    Telugu     & 4.00 & \cellcolor{gray!20}4.36 & +0.36 \\
    \midrule
    \textbf{Avg (11)} & \bfseries 4.56 & \cellcolor{gray!20}\bfseries 4.78 & \bfseries +0.22 \\
    \bottomrule
\end{tabular}%
\end{center}
\caption{Gemma4-12B $\to$ Qwen3.5-4B: Aya eval LLM-as-judge scores for G-CTKD with the original (Orig.) and reduced (Redu.) tokenizers.}
\label{tab:12b-scores}
\end{table}
}

\newcommand{\tabAlignmentMatrix}{%
\begin{table}[t]
\begin{center}
\setlength{\tabcolsep}{0.8mm}
\begin{tabular}{l|cc|cc}
\toprule
    & \multicolumn{2}{c|}{\textbf{Seq. Alignment \%}} & \multicolumn{2}{c}{\textbf{Cost \%}} \\
    \cmidrule(lr){2-3} \cmidrule(lr){4-5}
    \textbf{Teacher $\to$ Student} & \textbf{Original} & \textbf{Final} & \textbf{Tea} & \textbf{Stu} \\
    \midrule
    % Qwen $\to$ Gemma    & 36.8  & 91.4  &  &  \\
    % Qwen $\to$ Phi      & 54.9  & 97.7  &  &  \\
    Gemma4 $\to$ Phi4       & 17.6  & 74.1  & +103.7  & +3.7 \\
    Gemma4 $\to$ Qwen3.5    & 35.9  & 89.2  & +57.6  & +2.4 \\
    Qwen3.5 $\to$ Phi4      & 37.7  & 97.7  & +55.9 & +8.3 \\
    % Phi $\to$ Gemma     & 20.0  & 88.8  &  &  \\
    \bottomrule
\end{tabular}%
\end{center}
\caption{`Alignment-Maximizing Vocabulary Search' on Gemma4, Phi4-mini and Qwen3.5 tokenizers.}
\label{tab:alignment-matrix}
\end{table}
}

%% file: sections/intro.tex
\section{Introduction}

The advent of strong open-source LLMs makes cross-tokenizer knowledge distillation (CTKD) essential for transferring capabilities across model families. Most prior CTKD works minimize the per-position divergence (e.g., KLD or JSD) between teacher and student next-token predictions. However, because two models tokenize text differently, probability transfer is restricted to byte-aligned token positions; elsewhere, the student receives only weak supervision (e.g., cross-entropy~\cite{zhang2025dual} or chunk-level likelihood~\cite{minixhoferuniversal}). Consequently, the fraction of aligned positions (sequence alignment) and the probability mass on shared tokens (vocabulary alignment) bound the effectiveness of CTKD approaches~\cite{GOLDpatino2025unlocking}.

Prior CTKD works either assume high alignment~\cite{zhang2025dual} or design mechanisms to accommodate misalignment. Approximate-matching methods \cite{boizard2024towards, cui2025multi} match the shape of distributions, while projection methods~\cite{sreenivas2026x,zhang2025dual} learn shared representation at the cost of retraining. Independently constructed tokenizers might exhibit low sequence and vocabulary alignment~\cite{chen2025enhancing}. Prior works ignore or side-step this low-alignment regime; we address it directly.

Full alignment can be achieved through theoretically guided probability transfer methods~\cite{phan2025exact} that reduce both tokenizers to the byte level~\cite{singh2026cross}, though this comes at the cost of inflated sequence lengths. Similarly, Cross-Tokenizer Likelihood Scoring (CTLS)~\cite{phan2025cross} transfers probabilities to any target tokenizer, but its reliance on byte-level reduction and exponential worst-case complexity make it computationally inefficient. Overall, these methods overlook vocabulary structure, and apply extreme, tokenizer-agnostic reductions.

% Full alignment can be achieved through theoretically-guided probability transfer methods~\cite{phan2025exact} by reducing both tokenizers to byte-level~\cite{singh2026cross} at the cost of inflated sequence length. Cross-Tokenizer Likelihood Scoring (CTLS)~\cite{phan2025cross} transfers probability to any tokenizer, but its byte-level reduction and exponential worst-case complexity make it computationally inefficient. These methods overlook the vocabulary structure, and apply extreme tokenizer-agnostic reductions.

In this work, we show that selectively splitting a limited number of tokens (by deleting merges) in both teacher and student can significantly boost sequence alignment without the need to go to the byte level. However, probability transfer methods are not applicable to arbitrary merge deletions. To address this, we identify \emph{\textbf{exposure-closure}}, a structural property of the merge deletion set, which ensures that efficient probability transfer is possible between original and reduced vocabulary. \emph{Exposure-closure} enables any BPE-based LLM to function with a family of reduced tokenizers. We exploit this property to search for the student/teacher vocabulary pair that maximizes the sequence alignment while incurring significantly lower costs compared to byte-level reductions used in prior works. Performing CTKD in the newly discovered high-alignment regime unlocks effective knowledge transfer between heterogeneous teacher-student pairs. Our key contributions are as follows:

  % We also develop a competitive CTKD framework `G-CTKD' with improved loss-formulation compared to prior works. Together, improved CTKD training with high-alignment tokenizers unlocks effective knowledge transfer between heterogeneous teacher-student pairs. We validate our method via multilingual skill transfer from a Gemma4-E2B to a Qwen3.5-0.8B student. Our alignment maximized G-CTKD method outperforms prior CTKD methods with a $2.1:1$ win/loss ratio on downstream multilingual evals (code in supplementary).

% We improve pairwise sequence alignment by an average of $57$\% points on Gemma4~\cite{gemmateam2026gemma4technicalreport}, Phi4~\cite{abdin2024phi4technicalreport} and Qwen3.5~\cite{qwen35} models.  We validate our method via multilingual skill transfer from a Gemma4-E2B to a Qwen3.5-0.8B student. Our alignment maximized G-CTKD method outperforms prior CTKD methods with a $2.1:1$ win/loss ratio on downstream multilingual evals (code in supplementary).

% \paragraph{Key Contributions:}

\begin{enumerate}
  \item \textbf{Exposure-Closure:} A structural property that makes any BPE-based LLM compatible with a family of reduced tokenizers via zero-shot, lossless probability transfer.
  \item \textbf{Alignment-Maximizing Vocabulary Search:} A method to find high-alignment, exposure-closed tokenizer pairs while minimizing sequence length inflation.
  \item \textbf{Empirical Gains:} We improve sequence alignment by $57$ percentage points across Gemma4, Qwen3.5, and Phi4 models, and show that higher alignment boosts cross-tokenizer KD across different model families and sizes.
\end{enumerate}
% \begin{enumerate}
%   \item \textit{Exposure-Closure}: a property that makes any BPE-based LLM compatible with a family of reduced tokenizers.
%   \item \textit{Alignment-Maximizing Vocabulary Search}: a method to search for high-alignment tokenizer pairs within the \textit{exposure-closed} family while minimizing sequence length inflation for a given teacher/student LLM.
%   % based on their pair-specific tokenization discrepancies, achieving $57$\% average alignment improvements without byte-level reduction.
%   \item We achieve average sequence alignment improvement of $57$ percentage points on Gemma4, Qwen3.5 and Phi4 models and show that increased alignment along with improved loss-formulation boosts CTKD performance across model families (Qwen3.5, Granite-4.0) and sizes (Qwen3.5-0.8B, Qwen3.5-4B).
% \end{enumerate}

%% file: sections/background.tex
% background.tex
% This file provides the foundational concepts and notation needed for understanding
% exposure-closure and probability transfer in cross-tokenizer knowledge distillation.
% Intended use: \input{sections/background} into the main paper.

\section{Problem Setup}
\label{sec:background}

\subsection{BPE Fundamentals}

% \paragraph{Byte-level encoding and merge sequences.}
A byte-pair encoding (BPE) tokenizer (with vocabulary $\V$) is defined by a base alphabet $\A$ (typically bytes) and an ordered merge list $\M=(m_1,\ldots,m_M)$. Each merge $m_i:(t_i^L,t_i^R)\mapsto t_i$ performs a single left-to-right pass, replacing every non-overlapping adjacent pair matching $(t_i^L,t_i^R)$ with $t_i$. The encoding $\tok(x;\V)$ of a byte string $x\in\A^*$ under $\V$ is obtained by applying merges in index order  ($\vec{e}_0=x$):
\begin{align}
  % \vec{e}_0 &= x \text{ (byte sequence)}\\
  \vec{e}_i = \mathrm{merge}_i(\vec{e}_{i-1}) \quad\text{for } i=1,\ldots,M \label{eq:intermediate_encoding}
\end{align}

\subsection{Alignment Definition}
\label{subsec:alignment-def}

We formalize alignment by analyzing the intersection of student and teacher tokenization over a corpus. Tokenization of a string (with byte representation $x$) is a mapping where each token in the tokenized sequence $\vec{e}_M$ corresponds to a distinct byte span of $x$ ($x[i:j]$). A student token in $\vec{e}_M$ is said to be \emph{aligned} with a teacher token if the teacher's tokenization of the same $x$ contains a token with an identical byte span. \emph{Sequence alignment} is the proportion of student tokens in the corpus that are aligned. Separately, \emph{vocabulary alignment} is the proportion of student vocabulary tokens present in the teacher's vocabulary~\cite{tsiapalienhancing}.

\begin{figure*}[ht]
\centering
\includegraphics[width=\linewidth]{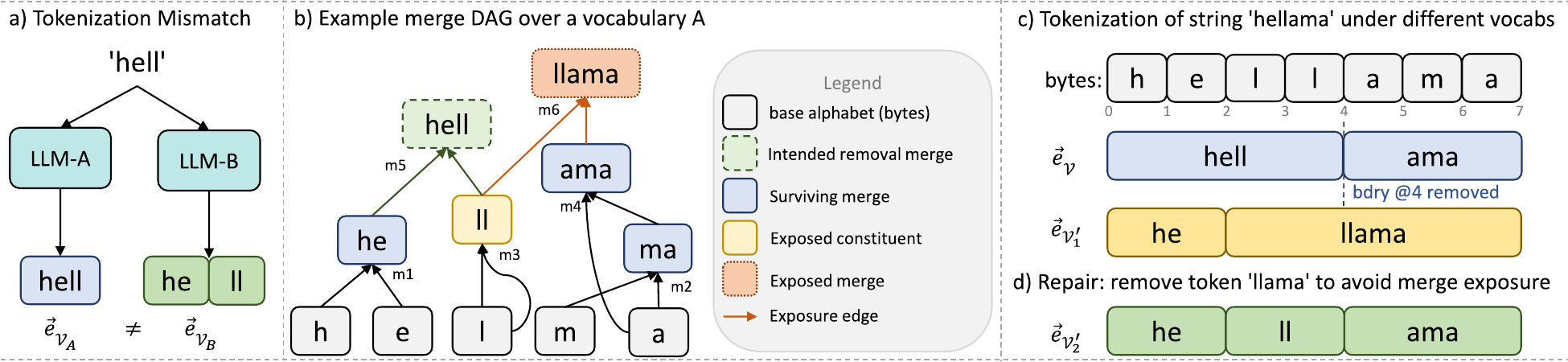}
\caption{Exposure-closure necessity:
\textbf{(a)} Tokenization mismatch motivates deleting the merge \textit{hell} from Vocabulary A. 
\textbf{(b)} Merge DAG over bytes $\{h, e, l, m, a\}$. Removing the merge \textit{hell} exposes \textit{ll}, allowing the merge \textit{llama} to fire.
\textbf{(c)} Demerge Reachability violated: the original encoding  $\vec{e}_\V$ splits at byte 4, but the reduced encoding $\vec{e}_{\V'_1}$ does not.
\textbf{(d)} The fix: removing both \textit{hell} and \textit{llama} ( exposure-closed reduction) aligns the encodings ($\vec{e}_{\V_{B}}$ vs $\vec{e}_{\V'_2})$, preserves the boundaries and enables lossless transfer.
}
\label{fig:exposure-counterexample}
\end{figure*}

\subsection{Vocabulary Reduction}

A reduced vocabulary $\V' = \V \setminus S$ is obtained by removing a deletion set $S$ of merges from the merge list $\M$. Deleting a merge/token must also delete any later dependent merges.

\begin{definition}[Well-formed removal]
\label{def:wf}

A removal set $S \subseteq \M$ is \emph{well-formed} if whenever $m_j \in S$ and later merge $m_k$ ($k>j$) has $t_j \in \{t_k^L, t_k^R\}$, we have $m_k \in S$.

% we use the terms merge deletion and token deletion interchangeably.

% Note that deleting a merge $m_i:(t_i^L,t_i^R)\mapsto t_i$ is equivalent to removing the token $t_i$ from the vocabulary, so w
\end{definition}

%% file: sections/related_work.tex
\section{Related Work}
\label{sec:related}

% Prior CTKD methods can be divided into three categories.

\paragraph{Approximate Matching.}
Approximate matching methods use coarse supervision to handle misaligned models. ALM~\citep{minixhoferuniversal} performs binarized top-1 KD on aligned token chunks to bypass the sequence alignment. Vocabulary mismatch is handled by performing distillation over shape of the distribution rather than individual tokens (ULD \citep{boizard2024towards}, MultiLevelOT \citep{cui2025multi}). GOLD \cite{GOLDpatino2025unlocking} improves over these methods by performing distribution matching over chunks for exactly matching tokens and defaults to ULD~\cite{boizard2024towards} otherwise. However, prior work \cite{sreenivas2026x} shows that GOLD's hybridized objective induces suppressed/noisy gradients on unshared tokens. Moreover, computing joint probabilities over multi-token spans remains intractable, leading to weak heuristics like ALM's top-1 KD~\citep{minixhoferuniversal} or GOLD's aggregation \cite{GOLDpatino2025unlocking} approaches which violate probability fundamentals. 

\paragraph{Projection Methods.}
DSKD \cite{zhang2025dual} use trainable projectors to align the output spaces. X-Token \cite{sreenivas2026x} learn heuristics-based projection matrix to map teacher probabilities to student space. However, these methods assume high sequence alignment ($>$90\%), and/or introduce probability supervision link between arbitrary teacher and student tokens which make them infeasible for low-alignment scenarios~\cite{chen2025enhancing}. 

% GOLD has been reported to be the SOTA approach \cite{sreenivas2026x}.

\paragraph{Aligning Models via Probability Transfer Methods} Another stream of works in the CTKD domain increase sequence alignment by performing vocabulary modifications and utilizing training-free probability transfer methods.
%\vspace{-0.3cm}

\textit{Approach 1: Naive byte-level reduction (simple but expensive):} A straightforward strategy is to reduce both models to byte-level~\cite{vieira2024language,phan2025exact} to achieve 100\% sequence alignment. However, byte-level reduction dramatically inflates sequence length, making it prohibitively expensive to run model forward passes. BLD~\cite{singh2026cross} attempts to mitigate this by replacing probability transfer with a learnable byte-level interface which fails to provide consistent improvements under distillation.

% however, introducing trainable components incurs performance drops that are difficult to recover.

%\vspace{-0.3cm}

\textit{Approach 2: Full-to-subset suffix-truncation (efficient but restrictive):} Cross-Tokenizer Likelihood Scoring (CTLS)~\cite{phan2025cross} provides an efficient alternative via \emph{full-to-subset} transfer: reduce a vocabulary by performing suffix-truncation; deleting merges only from the end of the merge list. However, real-world tokenizers exhibit scattered disagreements throughout the merge list, not concentrated at the end, making this method inapplicable for achieving alignment improvement.
%\vspace{-0.3cm}

\textit{Approach 3: Subset-to-full transfer (flexible but slow):} CTLS also proposes a complementary \emph{subset-to-full} direction: starting from byte-level, add merges back to reach any target vocabulary. Together with Approach 2, this direction is theoretically universal—any vocabulary built on the same alphabet is reachable. However, computing probabilities requires exponential worst-case complexity in the number of merges, and even approximate methods (beam search) are too slow for production-scale CTKD.

We answer these issues by identifying \textit{exposure-closure}, a structural condition that permits flexible reductions while ensuring efficient probability transfer. This enables targeted interior token deletions tailored to the specific tokenization differences of model pairs as opposed to extreme byte-level reductions used in prior works. Our proposed training-free `Alignment Maximization Vocabulary Search' algorithm implicitly identifies the appropriate reduction level needed to maximize the alignment for a given teacher-student pair while also improving the distillation signal quality at these positions.

%% file: sections/theory.tex
\section{Theory: Exposure Closure}
\label{sec:theory}

CTLS~\cite{phan2025cross} enables probability transfer for suffix-truncated reductions. We identify `demerge reachability', the exact property at the encoding level required to generalize this probability transfer. Next, we identify exposure-closure, a structural property of the deletion set that is necessary and sufficient to preserve demerge reachability.

\subsection{CTLS: Full-to-Subset Probability Transfer}

For a suffix truncation reduction $\V\to\V'$, sequence likelihoods can be transferred from the original space to the reduced space via the cover-sum identity. Given a reduced encoding $\ep = \tok(x;\V')$, a \emph{cover} is any full-vocabulary encoding $\vec{e}$ such that re-tokenization of $\vec{e}$ under $\V'$ contains $\ep$ as a prefix. The set of all covers is $\mathcal{C}(\ep)$. The \emph{cover-sum identity} aggregates the model's probability  over all covers:
\begin{equation}
\label{cover_eqn}
P_{\V'}(\ep) = \sum_{\vec{e} \in \mathcal{C}(\ep)} P_{\V}(\vec{e})
\end{equation}

\subsection{Demerge Reachability}
Under suffix truncation, the reduced encoding can be obtained from the original encoding by splitting the deleted tokens, which is equivalent to adding new boundaries in the original encoding. We formalize this property using the concepts of `demerge operator' and `demerge reachability'.

\paragraph{Redefining Tokenization.} During tokenization, a string $x$ starts from the byte level tokens and successive application of merges deletes boundaries to produce larger tokens. An encoding $\vec{e}$ can be represented using the set of boundary positions between consecutive tokens $B(\vec{e}) \subseteq \{0, 1, \ldots, |x|\}$. For a token sequence $\vec{e}$, application of merge $m_i$ removes boundaries. The \emph{firing set} $\fire_i(\vec{e})$ is the set of boundaries removed by the left-to-right pass of $m_i$ on sequence $\vec{e}$:
\[
  \fire_i(\vec{e}) \subseteq B(\vec{e}), \quad B(\mathrm{merge}_i(\vec{e})) = B(\vec{e}) \setminus \fire_i(\vec{e}).
\]

\paragraph{Demerge Operator.} For a token sequence $\vec{e}$ and a well-formed merge removal set $S$, the \emph{demerge operator} $\Dem_S(\vec{e})$ decomposes $\vec{e}$ by recursively splitting each deleted token. Starting with the highest-index deleted token $t_j$ (where $m_j \in S$), each occurrence of $t_j$ is replaced with its constituent pair $(t_j^L, t_j^R)$. Demerging only \emph{adds} boundaries (at the split point between $(t_j^L, t_j^R)$); it never removes them:
\begin{equation}
\label{eq:dem-boundaries}
B(\Dem_S(\vec{e})) = B(\vec{e}) \cup I_S(\vec{e})
\end{equation}
where $I_S(\vec{e})$ is the set of interior boundaries created by splitting deleted tokens.

\begin{definition}[Demerge Reachability]
\label{def:reachability}
Two vocabularies $\V$ and $\V' = \V \setminus S$ are \emph{demerge reachable} if:
\[
\tok(x;\V') = \Dem_S(\tok(x;\V)) \text{ } \forall \text{ } x
\]

\end{definition}

Intuitively, the original encoding token boundaries should be a subset of the reduced encoding token boundaries. In \cref{fig:exposure-counterexample}(c,d), $\vec{e}_{\V}$ and $\vec{e}_{\V'_1}$ are not demerge reachable while the $\vec{e}_{\V}$ and $\vec{e}_{\V'_2}$ are demerge reachable.  

\paragraph{Probability Transfer via Demerge Reachability.} Full-to-subset probability transfer of CTLS holds for all demerge reachable reductions $\V'$ (proof in \appref{app:ctls_basics_theory}).

\subsection{Exposure-Closure}
\label{sec:exposure_closure}
Suffix-truncation reductions trivially satisfy the demerge reachability condition. Can demerge reachability apply to a more general set of reductions (deleting interior merges)? 

\paragraph{The exposed constituent problem.}
Deleting a merge from the middle of the vocabulary exposes its constituent tokens to later merges thus potentially causing the  demerge reachability to break. For example in~\cref{fig:exposure-counterexample}, deleting $m_5$  exposes its right constituent \texttt{ll} to a later surviving merge $m_{j=6}(j>i)$. $m_6$  merges \texttt{ll} with \texttt{ama} to produce \texttt{llama} thus removing an original encoding boundary (bdry @ 4). To prevent this, we must delete all later merges (e.g., $m_6$) that use the deleted merges' right constituent as their left constituent or vice versa. More generally, we must enforce that every surviving merge fires on exactly the same boundaries in both the original and reduced vocabularies. We formalize this as  \emph{exposure-closure}.

\begin{definition}[Exposure-closure]
\label{def:exposure}
Deletion set $S$ is \emph{exposure-closed} if, for every surviving merge $m_i \in \M \setminus S$, exposing deleted-token constituents does not enable $m_i$ to fire at new boundaries. The firing set of $m_i$ remains unchanged on the reduced and full-vocabulary intermediate encodings:
\begin{equation}
\label{eq:exposure-closed}
\fire_i(\ep_{i-1}) = \fire_i(\vec{e}_{i-1})
\quad \forall m_i \in \M \setminus S \text{ } \forall x \in \mathcal{A}^*,
\end{equation}
\end{definition}

where $\vec{e}_{i-1}$ denotes the intermediate encoding (Eq.~\ref{eq:intermediate_encoding}) under $\V$ and $\ep_{i-1}$ the corresponding intermediate encoding under $\V' = \V \setminus S$ obtained by applying the surviving merges in $\V'$ up to index $i-1$ in the merge list.

% \subsubsection{Theorem: Exposure-Closure Characterizes Demerge Reachability}

\begin{theorem}[Exposure-closure $\Leftrightarrow$ demerge reachability]
\label{thm:exposure-closure-main}
Let $S$ be a well-formed removal set. Then:
\begin{align*}
  S \text{ is exposure}\text{-closed   }\Leftrightarrow\text{   } 
  \V \text{ and } \V' \text{ are demerge reachable}
\end{align*}

\end{theorem}

Proof in \appref{app:exposure-reachability}. 

% Consequently, the full-to-subset probability transfer of CTLS applies to every exposure-closed reduction. 

\paragraph{Generalization of CTLS Full-to-Subset Transfer.}
Even though exposure-closure permits interior deletions, the deleted merges remain \emph{deferrable}—they can be reformulated as acting at the end of the merge chain (guaranteed by demerge reachability). The consequence is that exposure-closed reductions are theoretically equivalent to the suffix-truncation case analyzed by CTLS. Therefore, we can directly apply the cover-sum identity and probability aggregation mechanism of CTLS to compute the next token prediction distribution in any exposure-closed reduced vocabulary. 

% TODO : remove this % We provide detailed proof in the supplementary.

\paragraph{Exposure-closure enables principled vocabulary design.} Exposure closure permits interior deletions, expanding the possible space of reduced vocabularies. Effectively, any LLM trained with a BPE-based vocabulary can now be used with a family of reduced vocabularies. This enables new use cases: aligning teacher/student vocabularies for efficient distillation, ensembling models with different vocabularies; or speculative decoding with heterogeneous draft and target models.

%% file: sections/method.tex
% method.tex
% This file is intended to be \input{method} into the main paper.
% It requires \usepackage{algorithm} and \usepackage{algpseudocode} in the host document.
% Macros used: \V, \Vt, \Vs, \A, \M, \tok, \dec, \fire, \Dem, \Rem, \ep
% Theorem environments: theorem, definition, remark (must be defined in host)

\section{Methodology}
\label{sec:method}

\subsection{Alignment-Maximizing Vocabulary Search}
\label{sec:method-search}

Sequence alignment between heterogeneous model pairs can improve when we delete merges from one vocabulary. As seen in~\cref{fig:exposure-counterexample}, splitting the token $\texttt{hell} \to (\texttt{he},\texttt{ll})$ in the model $A$ ensures that the previously-unaligned position becomes aligned, raising sequence alignment. However, as shown in \cref{sec:exposure_closure}, removing random merges from the tokenizers can break the probability transfer mechanism required to transfer the LLM from the original to the reduced vocabulary space. Hence, we need to search for the exposure-closed reductions  $\V'_A = \V_A \setminus S_A$ and $\V'_B = \V_B \setminus S_B$ that maximize the sequence alignment between the models.

\paragraph{Exposure-closed deletion.}

Suppose that we want to delete a merge $m_i=(t_i^L,t_i^R\to t_i)$ from a vocab while maintaining exposure-closure. This requires deleting every later merge $m_j(j>i)=(t_j^L, t_j^R \to t_j)$ that violates \emph{(i) Well-Formedness:} $m_j$ uses $t_i$ as a constituent $(t_j^L = t_i \lor t_j^R = t_i)$,  or \emph{(ii) Exposure Closure:} $m_j$ can fire when  $t_i$ is split back into its constituents. $(t_j^L = t_i^R \lor t_j^R = t_i^L)$. We compute this resulting \emph{forced-deletion set} $\mathrm{RCH}(m)$: starting from $m_i$, it recursively adds any later merge triggered by either condition until none remains. In the appendix, we provide the algorithm (\appref{app:algorithms}) to compute $\mathrm{RCH}(m)$ and prove (\appref{app:alg1-closure}) that the returned deletion set is always exposure-closed.

\paragraph{Reward and cost of a deletion.}
Splitting a token might increase alignment but it comes at the cost of producing a longer token sequence. We quantify this trade-off with two per-merge quantities. When merge $m$ is deleted: \emph{merge-reward} $r_m$ measures aligned tokens gained; \emph{merge-cost} $c_m$ measures increase in number of tokens due to the token splitting over a corpus. Since removal of a merge $m$ forces the deletion of $RCH(m)$, we accumulate merge-reward and merge-cost over its forced-deletion set.
\[
  \mathrm{rew}(m)=\!\!\!\sum_{m'\in\mathrm{RCH}(m)}\!\!\! r_{m'},\qquad
  \mathrm{cost}(m)=\!\!\!\sum_{m'\in\mathrm{RCH}(m)}\!\!\! c_{m'},
\]
Given, the aligned token count ($A$) and total token count ($L$) before reduction, we score each merge $m$ by \emph{projected alignment}, the alignment achieved by applying this deletion:
\[
  \mathrm{score}(m)=\dfrac{A+\mathrm{rew}(m)}{L+\mathrm{cost}(m)}.
\]

\paragraph{Alignment Maximization via Alternating Deletion.}
Sequence alignment is a joint property of both tokenizers: each merge's reward depends on the other tokenizer's segmentation. Reducing one tokenizer changes the reward landscape for the other. To jointly optimize both vocabularies, we alternate the merge-removal process between models across successive rounds (Algorithm~\ref{alg:search}). A round reduces one tokenizer while keeping the other fixed, then the next round reverses the roles. Within a round, the algorithm chooses merge deletion candidates greedily, deleting the highest-scoring merge, along with its forced-deletion set. We use a per-round deletion cost budget $\beta$ to restrict the maximum percentage increase in sequence length $L$. The alternation continues until convergence: no merge removal from either tokenizer increases alignment.

\newlength{\redVcmtw}
\settowidth{\redVcmtw}{$(V,\bar V) \gets (\V'_t,\V'_s)$ if $r$ even, else $(\V'_s,\V'_t)$}
\begin{algorithm}[tb]
\caption{Alignment-Maximizing Vocabulary Search}
\label{alg:search}
\begin{algorithmic}[1]
\Require{Tokenizers $\Vt,\Vs$; corpus $\mathcal{D}$; per-round cost budget $\beta$}
\Ensure{Reduced tokenizers $\V'_t,\V'_s$}
\State $\V'_t \gets \Vt$;\ \ $\V'_s \gets \Vs$;\ \ $r \gets 0$;\ \ $\mathrm{stall} \gets 0$
\While{$\mathrm{stall} < 2$} \Comment{stop at convergence}
  \State $(V,\bar V) \gets (\V'_t,\V'_s)$ if $r$ even, else $(\V'_s,\V'_t)$
  \Statex \makebox[\redVcmtw][r]{$\triangleright$ reduce $V$ against fixed reference $\bar V$}
  \For{each surviving $m \in (m_{|V|},\ldots,m_1)$ in order}
    \State split all occurrences of $m$
    \State estimate $r_m, c_m$ over $\mathcal{D}$ vs.\ fixed $\bar V$
  \EndFor
  \State $A \gets$ align-token count;\ \ $L \gets$ encoding len;\ \ $L_0 \gets L$
  \State $\mathrm{del} \gets \emptyset$;\ \ $\mathrm{moved} \gets \textsc{false}$
  \While{$(L - L_0)/L_0 < \beta$} \Comment{per-round length cap}
    \For{each surviving candidate merge $m$ }
      \State $\mathrm{rew}(m) \gets \sum_{m' \in \mathrm{RCH}(m)\setminus \mathrm{del}} r_{m'}$
      \State $\mathrm{cost}(m) \gets \sum_{m' \in \mathrm{RCH}(m)\setminus \mathrm{del}} c_{m'}$
      \State $\mathrm{score}(m) \gets (A + \mathrm{rew}(m)) / (L + \mathrm{cost}(m))$
    \EndFor
    \State $m^\star \gets \arg\max_m \mathrm{score}(m)$
    \If{$\mathrm{score}(m^\star) \le A/L$}
      \State \textbf{break} \Comment{no removal increases alignment}
    \EndIf
    \State $\mathrm{del} \gets \mathrm{del} \cup \mathrm{RCH}(m^\star)$;\ \ $\mathrm{moved} \gets \textsc{true}$
    \State $A \mathrel{+}= \mathrm{rew}(m^\star)$;\ \ $L \mathrel{+}= \mathrm{cost}(m^\star)$
  \EndWhile
  \State delete $m \in \mathrm{del}$ from $V$; retokenize $\mathcal{D}$;\ \ $r \gets r+1$
  \State $\mathrm{stall} \gets 0$ if $\mathrm{moved}$ else $\mathrm{stall}+1$
\EndWhile
\State \Return $\V'_t,\V'_s$
\end{algorithmic}
\end{algorithm}

\subsection{Forward Pass in Reduced Vocabulary Space}
\label{sec:method-ctkd}

% For a input encoding $\ep$ (length $L'$) in the reduced vocabulary space, we must compute next-token prediction distribution in the \emph{reduced} space while running the model in the \emph{original} vocabulary space.

In \appref{app:algorithms}, we provide the algorithm to run the forward pass (next-token prediction distribution) in the reduced space for an input encoding $\ep$. Reduced space forward pass requires running the model in the \emph{original} space at each token boundary in $\ep$. Each prefix $\ep[:k]$ is re-tokenized to its corresponding encoding $\evecj{k}$ in original vocabulary space which is needed to obtain the required logits $P_{\V}(\cdot \mid \evecj{k})$. Next, we map probabilities from the original space to the reduced space using the cover-sum identity (Eq.~\ref{cover_eqn}). This yields the target distribution $P_{\V'}(\cdot \mid \ep[:k])$ in the reduced space.

%\vspace{-0.3cm}
\paragraph{Efficient stacking via exposure-closure.}  Executing the above procedure naively requires a separate forward pass for each token position which is expensive. We show that when a removal set $S$ is exposure-closed, the original space encoding $\evecj{k}$ corresponding to $\ep[:k]$ can be obtained by simply adding one extra token at the end of a previous encoding  $\evecj{k-j}$. This enables stacking of all $L'$ re-encoded prefixes into a single sequence. Hence, forward pass computation in reduced space requires $O(1)$ forward passes in original space. Note that this single pass runs over the (longer) reduced-space sequence $L'$, so the extra cost of operating in reduced space is precisely its sequence-length increase (refer to \appref{app:ctls_basics_efficiency} for detailed proof).

\subsection{Ghost Cross-Tokenizer Knowledge Distillation}
\label{sec:ghost}
% Despite the increased alignment between Teacher and student models achieved via our Algorithm 1, there still remain some amount of tokenization mismatches. In this section, we propose a new Cross Tokenizer Distillation training objective that handles these differences.

Heterogeneous LLMs with different vocabularies produce probability distributions over different sets of tokens (different support), making standard divergence losses inapplicable. Probabilities over shared tokens can be matched directly. However, the unshared tokens appearing in one vocabulary but not the other, must be handled properly. Excluding the unshared tokens from the divergence objective~\cite{GOLDpatino2025unlocking} leads to suppressive gradients on these unshared tokens~\cite{sreenivas2026x}. To solve this, we adopt the ghost token mechanism~\cite{anshumann-etal-2025-sparse} from sparse KD domain, which provides exact targets on shared tokens while distributing the remaining probability mass among the unshared tokens. We augment the distribution by collapsing all unshared probability mass into a single ghost token:

 % and up-scaled targets on shared tokens~\cite{anshumann-etal-2025-sparse}
% Distribution based Knowledge Distillation methods use divergence loss such as KLD between the teacher and student output distributions.
% KL-divergence distillation requires matching distributions over identical vocabularies. In cross-tokenizer setting, for aligned context, probabilities can be matched directly for the tokens shared between both the vocabularies. However, handling the remaining probability mass remains crucial. Naive approaches either (i) discard unmatched probability mass, introducing gradient bias~\cite{anshumann-etal-2025-sparse}, or (ii) use approximate methods like Wasserstein distance~\cite{cui2025multi, GOLDpatino2025unlocking}, which suppress gradients on correctly-matched tokens~\cite{sreenivas2026x}. We instead use a \emph{ghost token} mechanism~\cite{anshumann-etal-2025-sparse} to handle unmatched vocabulary mass, a formulation which provides exact gradients to the shared tokens. We augment the distribution by collapsing all unshared probability mass into a single ghost token.

\[
  P^{\text{aug}}(t \mid e_{<i}) = \begin{cases}
    P(t \mid e_{<i}) & \text{if } t \in \text{shared} \\
    \sum_{t' \notin \text{shared}} P(t' \mid e_{<i}) & \text{if } t = \text{ghost}
  \end{cases}
\]

Both augmented distributions now have the same support (shared tokens + ghost), making KL divergence computable:
\[
  \mathcal{L}_{\text{KD}}(i) = D_{\text{KL}}\left( P^{\text{aug}}_t(\cdot \mid e^t_{<i}) \Vert P^{\text{aug}}_s(\cdot \mid e^s_{<i}) \right)
\]

At unaligned sequence positions, direct distribution matching is impossible (the context differs), so we fall back to standard cross-entropy $\mathcal{L}_{\text{ce}}$ loss. The combined loss is:

\[
  \mathcal{L} = \sum_{i \in \text{aligned}} \big( \lambda .\mathcal{L}_{\text{KD}}(i) + (1-\lambda) . \mathcal{L}_{\text{ce}}(i) \big) +  \sum_{i \in \text{unaligned}} \mathcal{L}_{\text{ce}}(i)
\]
where $\lambda$ is the KD weight hyperparameter. We refer to this loss formulation as the `G-CTKD' approach.

%% file: sections/results.tex
\section{Experiments}
\label{sec:results}

\tabAlignmentMatrix

\subsection{Alignment Maximizing Vocabulary Search}

We choose 11 languages (listed in~\appref{app:alignment-increase}) from the massively multilingual Aya dataset~\cite{singh2024aya} for our main experiments. This setting is representative of the domain where model families actually differ in their tokenization. On English text, tokenizers agree on most (>$90\%$)~\cite{zhang2025dual} token boundaries while we start from  baseline sequence-alignment average as low as $18\%$  (Table~\ref{tab:alignment-matrix}).

\begin{figure*}[t]
\centering
\subfigure[Gemma4 deleted merge position histogram]{\includegraphics[width=0.33 \linewidth]{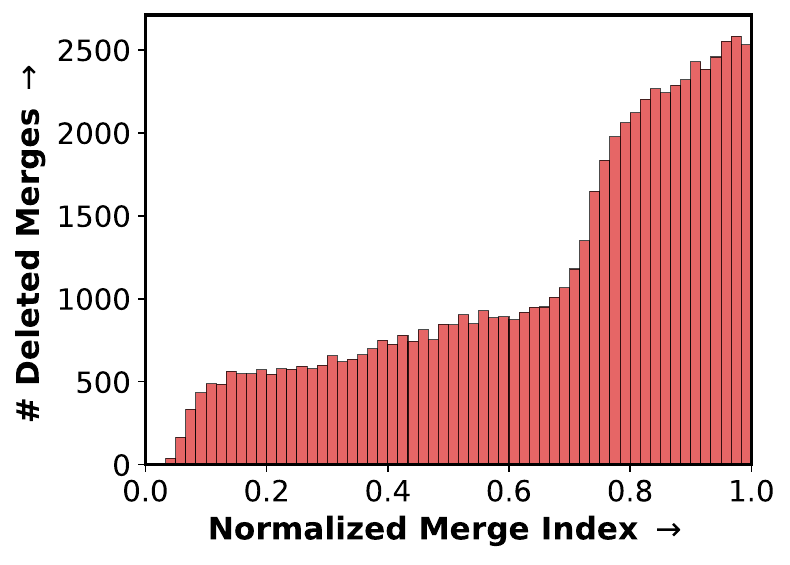}\label{fig:deleted_merges}}
\subfigure[Gemma4 common-token probability mass]{\includegraphics[width=0.33 \linewidth]{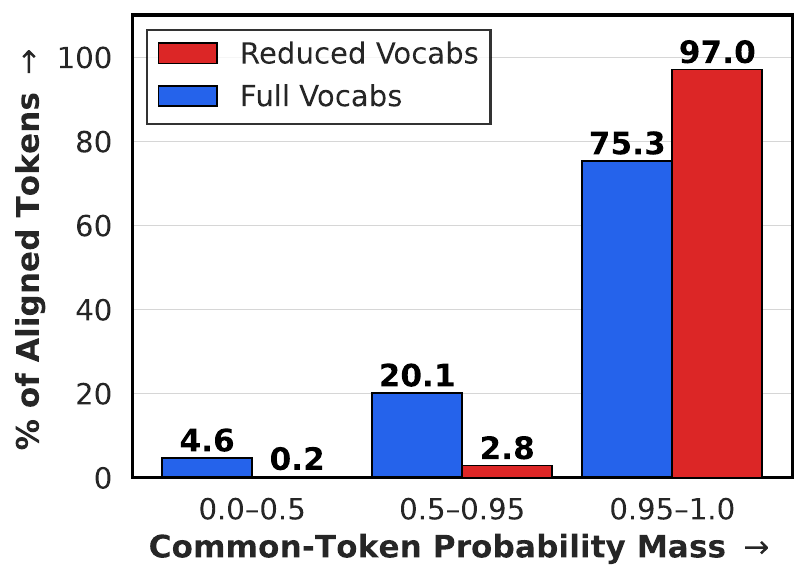}\label{fig:probe-mass}}
\subfigure[Alignment vs CTKD performance]{\includegraphics[width=0.33\linewidth]{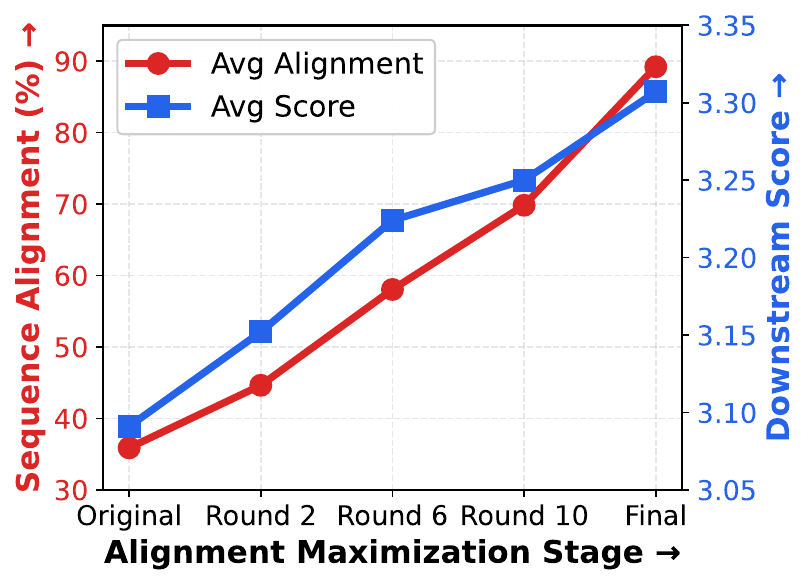}\label{fig:progression}}
\caption{On `Gemma4-E2B $\to$ Qwen3.5-0.8B', our `Alignment Maximizing Vocab Search' removes interior tokens to maximize alignment, aggregates probability mass towards common tokens and improves  downstream CTKD performance consistently.}
\label{fig:results-downstream}
\end{figure*}

% The search converges quickly---in $15$, $17$, and $28$ rounds for the Qwen3.5$\to$Phi4, Gemma4$\to$Qwen3.5, and Gemma4$\to$Phi4 pairs respectively (per-round trajectories in the supplementary)

We apply the `Alignment-Maximizing Search' (Algorithm~\ref{alg:search}) pairwise to Gemma4~\cite{gemmateam2026gemma4technicalreport}, Qwen3.5~\cite{qwen35} and Phi4(mini)~\cite{abdin2024phi4technicalreport} tokenizers to search for high alignment vocabularies, using a representative subset of the training data ($400$ samples per language). The algorithm runs alternately with a fixed cost budget of $\beta=5\%$ for 15-30 rounds until convergence. The pairwise alignment scores (Table~\ref{tab:alignment-matrix}) improve consistently across all three combinations with an average improvement of $57$ percentage points. The vocabulary search runs in under an hour on 128 CPU cores and 4 H100 GPUs. Detailed results including implementation details and per round reward/cost have been provided in \appref{app:search-hardware}.

\paragraph{Tokenization efficiency and the cost of reduction.}
Tokenization efficiency varies substantially across architectures (Gemma4: $7.6$, Qwen3.5: $4.8$, Phi4: $3.4$ bytes/token) in multilingual settings. Our search exploits this asymmetry. It preferentially deletes high-reward, low-cost merges from the more specialized tokenizer, driving the teacher's tokenization efficiency down towards the student without going to byte level. After reduction, Gemma4 matches Qwen3.5's $4.8$ and reaches $4.2$ against Phi4, while Qwen3.5 matches Phi4's $3.4$. The resulting longer teacher sequences (Table~\ref{tab:alignment-matrix}) add overhead to the reduced-space forward pass (\cref{sec:method-ctkd}), but this overhead is inherent to cross-model distillation: any method that delivers the exact next-token distribution at every student token position must evaluate the teacher at those boundaries, pushing the teacher's sequence length toward the student's. 

% Our reduced tokenizers sit at this floor.

\paragraph{Suffix truncation is a strictly weaker baseline.}
We also perform \emph{suffix truncation} reductions to compare the cost incurred for reaching similar alignment ranges as our method. On Qwen3.5$\to$Phi4, suffix truncation collapses both vocabularies to byte level to reach similar alignment ($97.7\%$). This increases the Qwen3.5 sequence length by a factor of $4.4$ and Phi4 by $3.4$, versus a factor of only $1.6$ and $1.1$ for our interior deletions. Interestingly, with Gemma4, suffix-truncation fails to reach similar alignment level even after full reduction. Since Gemma4 base alphabet includes characters, no suffix-truncated deletions yield a byte-level common ground.

% , and the character-forming merges Qwen3.5 must retain are interleaved in the merge tail with the subword merges it must drop, so no single tail cutoff isolates them---capping alignment at $77\%$ (well below Table~\ref{tab:alignment-matrix}). 

\subsection{Analysis: Alignment Maximization}
\label{subsec:alignment_max}

Next, we analyze the `Alignment Maximization' algorithm using the Gemma4-Qwen3.5 pair (per language alignment increase reported in \appref{app:alignment-increase}).

\paragraph{Normalization-Aware alignment.}
When aligning sequences, prior works~\cite{GOLDpatino2025unlocking} assume same text-to-byte mapping across tokenizers, an assumption which breaks under different pre-tokenization normalization schemes (NFC, NFD, etc). Instead, we map each token to its byte-span in the original un-normalized text to correctly calculate `Normalization-Aware' alignment. As seen in \appref{app:alignment-increase} (Column 3 vs 4), this significantly affects the alignment calculation on Punjabi and Bengali scripts.

 % We also empirically verify the lossless probability transfer claim under \emph{exposure-closed} reductions. Table~\ref{tab:invariance} confirms that under cross entropy based training, the forward-pass CE loss (and hence the sequence level probability) and the gradient vectors remain preserved for the models under reduction.
\paragraph{Lossless interior deletions}
The key property enabling alignment maximization via Algorithm 1 is \emph{exposure-closure} as it  permits targeted interior deletions. ~\cref{fig:deleted_merges} shows the result: deletions in Gemma4 span the full vocabulary, from $m_{4400}$ to the tail. Table~\ref{tab:invariance} verifies that for cross-entropy training, forward-pass loss and back-propagated gradients remain within numerical precision under exposure-closed reductions. The lossless guarantee of exposure-closed reductions holds under extreme deletions (up to $80\%$ of merge deletions) (shown in \appref{app:grad-extreme}). This allows us to train in the reduced space for runs that require high alignment while evaluating/deploying in the original vocabulary space.

\tabfullInvariance

\paragraph{Alignment improves the transferred signal.}
The divergence loss in G-CTKD and GOLD~\cite{GOLDpatino2025unlocking} matches teacher and student distributions over tokens common to both vocabularies. Hence, the teacher signal contained in the non-shared tokens is either aggregated or  lost~\cite{sun2026simct}. ~\cref{fig:probe-mass} demonstrates that under vocabulary reduction, 97.0\% of aligned positions concentrate $\geq 0.95$ of the teacher's mass on common tokens, versus only 75.3\% under the original tokenizers. Alignment maximization thus delivers a compound benefit: it not only exposes more aligned positions but simultaneously elevates the signal quality at those positions by shifting the probability mass to the shared tokens.

\tabMainResults

\tabAlignmentEffect
\subsection{CTKD Training Details}
To demonstrate the impact of sequence alignment increase on CTKD, we transfer multilingual-skills from Gemma4-E2B-it to Qwen3.5-0.8B model using the Aya dataset~\cite{singh2024aya} on 11 languages. Similar to prior work~\cite{sun2026simct}, we perform KD on teacher-generated data. For each prompt in the Aya dataset, the student is trained on diverse teacher completions. The student models are then evaluated using LLM-as-judge ($1$ - $7$ scale) evaluations over the Aya evaluation suite using GPT-5.4-mini judge. Additionally, pairwise win rates are also reported using the Qwen3.6-35B-A3B judge. 

\textbf{Baselines:} We compare against \textbf{SFT} baseline trained using cross-entropy-only fine-tuning. We also compare our method against \textbf{ALM}~\cite{minixhoferuniversal} and \textbf{GOLD}~\cite{GOLDpatino2025unlocking}, two competitive CTKD baselines. We refer the reader to the `Reproducibility' section (\appref{app:reproducibility}) for full details related to dataset proportions, data generation, evaluation and hyperparameter search.

\subsection{Cross-Tokenizer Distillation Results}
\label{sec:main-results}

\begin{figure}[t]
\centering
\includegraphics[width=0.7\linewidth]{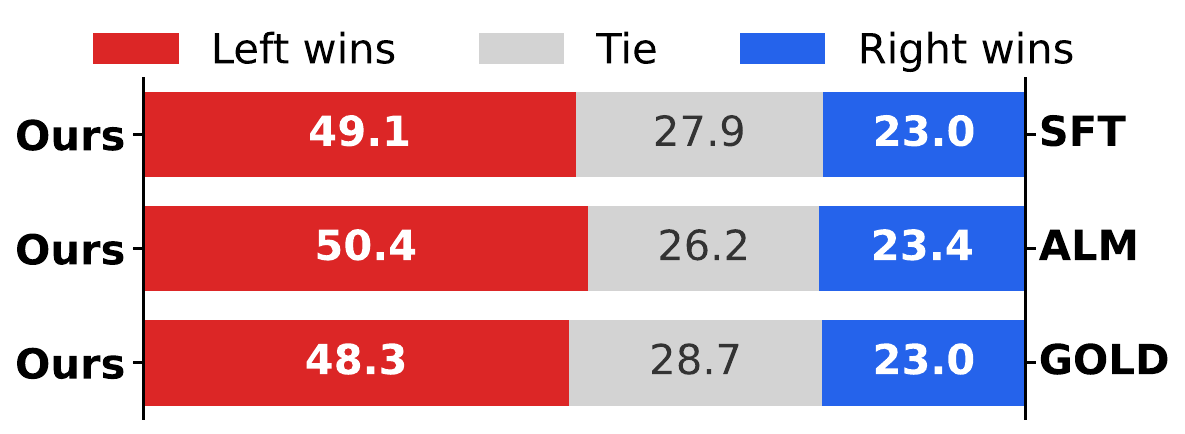}
\caption[Pairwise win/tie/lose rates.]{Pairwise win/tie/lose rates using LLM-as-judge for \textit{Ours}-CTKD against \textit{SFT}, \textit{ALM} and \textit{GOLD}.}
\label{fig:winrate}
\end{figure}

We perform Gemma4-E2B-it → Qwen3.5-0.8B distillation using the high-alignment vocabularies obtained in~\cref{subsec:alignment_max} and the ghost-token KL-divergence loss (G-CTKD from~\cref{sec:ghost}). As seen in Table~\ref{tab:main-results}, our approach significantly improves the performance over SFT and CTKD baselines across all eleven languages, raising the mean LLM-as-judge score by at least $+0.37$ points. Under pairwise preference analysis (\cref{fig:winrate}), our method wins on roughly $50.0\%$ of prompts versus around $23\%$ losses (a  $>2\times$ win/loss ratio). This represents a broad, per-prompt improvement in quality.

GOLD performs competitively compared to the SFT baseline but fails to provide any improvements when sequence alignment is low. \citet{GOLDpatino2025unlocking} discuss the adverse impact of low tokenizer similarity on their approach. We ran an extensive hyperparameter search to find the optimal settings for ALM (details in \appref{app:alm-search}), but it performs much worse compared to all other approaches. GOLD's superior performance over ALM indicates that ALM's binarized chunk-level KD objective fails to effectively extract useful teacher information.

% , not an artifact of a few outlier per-language results.

\subsection{Effect of Alignment Maximization}
\label{sec:align-effect}

\paragraph{Improvements across CTKD methods.} To isolate the contribution of vocabulary reduction, Table~\ref{tab:align-effect} compares cross-tokenizer methods using original versus reduced tokenizers. Reduction improves both the methods: GOLD's mean score rises from $2.92$ to $3.05$ ($+0.13$), and G-CTKD method improves from $3.10$ to $3.30$ ($+0.20$).

\paragraph{Alignment directly drives performance gains.} We also perform multiple training runs using reduced tokenizers from intermediate rounds of the alignment-maximization search. As alignment rises from $36\%$ (original tokenizers) to $89\%$ (reduced), the mean LLM-judge score increases monotonically (\cref{fig:progression}) across the five checkpoints (Spearman $\rho=1.0$) and approximately linearly (Pearson $r=0.98$, $R^2=0.96$). The improvement is broad: all eleven languages gain end-to-end with a positive per-language alignment-score correlation (mean $r=0.88$). Higher alignment is thus consistently associated with better downstream transfer.

\subsection{Additional Results}
\label{sec:additional-results}
% We further evaluate the impact of alignment maximization on two additional teacher--student pairs. For each pair, we compare G-CTKD trained with the original versus the alignment-maximized reduced tokenizers (detailed per-language results are provided in \appref{app:additional-results}). 

Detailed per-language improvements for the results reported below have been provided in \appref{app:additional-results}. 

\paragraph{Different student family and languages.} We distill Gemma4-E2B-it into Granite-4.0-1B-Base~\cite{granite2025} on a subset of 10 Aya languages officially supported by the Granite-4.0 family of models. The alignment-maximizing search raises sequence alignment from $47.1\%$ to $73.9\%$. G-CTKD with reduced tokenizers improves the Aya eval score from $4.41$ to $4.89$ ($+0.47$), improving on every language.

\paragraph{Larger teacher and student.} We also distill Gemma4-12B into Qwen3.5-4B, using the same original and reduced tokenizers (\cref{sec:main-results}). Vocabulary reduction improves the mean LLM-as-judge score of G-CTKD from $4.56$ to $4.78$ ($+0.22$), with gains on all eleven languages.

%% file: sections/proof.tex
\section{Preliminaries and Notation}

This section restates key definitions and the main theorem from the main paper for self-containment.
\subsection{Notation and BPE Fundamentals}

\paragraph{Byte-level encoding and merge sequences.}
A byte-pair encoding (BPE) tokenizer is defined by a base alphabet $\A$ (typically bytes $\{0,\ldots,255\}$) and an ordered merge list $\M=(m_1,\ldots,m_M)$. Each merge $m_i:(t_i^L,t_i^R)\mapsto t_i$ performs a single left-to-right pass, replacing every non-overlapping adjacent pair matching $(t_i^L,t_i^R)$ with $t_i$. In our work, we use the words merge deletion and token deletion interchangeably. The encoding of a byte string $x\in\A^*$ under vocabulary $\V$ is obtained by applying merges in index order:
\begin{align}
  \vec{e}_0 &= x \text{ (byte sequence)}\\
  \vec{e}_i &= \mathrm{merge}_i(\vec{e}_{i-1}) \quad\text{for } i=1,\ldots,M \label{supp:eq:intermediate_encoding}\\
  \tok(x;\V) &= \vec{e}_M.
\end{align}

\subsection{Boundaries and Firing Sets}

A BPE tokenizer produces a sequence of tokens for a string $x$ by applying merges in order. We view this outcome as a set of boundary positions between consecutive tokens. For a token sequence $\vec{e}$:
\[
  B(\vec{e}) \subseteq \{0, 1, \ldots, |x|\} \quad \text{(boundary positions)}
\]
Application of merge $m_i:(t_i^L,t_i^R)\mapsto t_i$ removes boundaries by deleting the token separator between $(t_i^L,t_i^R)$. The \emph{firing set} $\fire_i(\vec{e})$ is the set of boundaries removed by the left-to-right pass of $m_i$ on sequence $\vec{e}$:
\[
  \fire_i(\vec{e}) \subseteq B(\vec{e}), \quad B(\mathrm{merge}_i(\vec{e})) = B(\vec{e}) \setminus \fire_i(\vec{e}).
\]

\subsection{Vocab Reduction}
\paragraph{Vocabulary reduction}
A reduced vocabulary $\V' = \V \setminus S$ is obtained by removing a set $S$ of merges. Reduction imposes a structural constraint: if merge $m_i$ is deleted, every later merge $m_j$ (where $j>i$) that uses $m_i$'s output token as a constituent must also be deleted (otherwise $m_j$ would reference a non-existent token). Formally:

\begin{definition}[Well-formed removal]
\label{supp:def:wf}

A removal set $S \subseteq \M$ is \emph{well-formed} if whenever $m_j \in S$ and later merge $m_k$ ($k>j$) has $t_j \in \{t_k^L, t_k^R\}$, we have $m_k \in S$.
\end{definition}

We freely identify a merge with the token it creates; in particular we write $t_i\in S$ (resp.\ $t_i\notin S$) to mean $m_i\in S$ (resp.\ $m_i\notin S$), and call $t_i$ a \emph{deleted} or \emph{surviving} token accordingly. 

\paragraph{Tokenization under Vocabulary reduction.}  $\vec{e}_{i-1}$ denotes the intermediate encoding under $\V$ and $\ep_{i-1}$ the corresponding intermediate encoding under $\V' = \V \setminus S$ obtained by applying the surviving merges in $\V'$ up to index $i-1$ in the merge list.

\subsection{Demerge and Exposure Closure}

\paragraph{Demerge Operator}
For a token sequence $\vec{e}$ and a well-formed removal set $S$, the \emph{demerge operator} $\Dem_S(\vec{e})$ decomposes $\vec{e}$ by recursively splitting each deleted token ($t_i \mapsto (t_i^L,t_i^R)$) in decreasing index order. Demerging only \emph{adds} boundaries; it never removes them:
\begin{equation}
\label{supp:eq:dem-boundaries}
B(\Dem_S(\vec{e})) = B(\vec{e}) \cup I_S(\vec{e})
\end{equation}
where $I_S(\vec{e})$ is the set of interior boundaries created by splitting deleted tokens.

\paragraph{Remerge Operator}
For a token sequence $\vec{e}$ and a well-formed removal set $S$, the \emph{remerge operator} $\Rem_S(\vec{e})$ merges tokens in $\vec{e}$ by applying each deleted merge ($t_i \mapsto (t_i^L,t_i^R)$) in increasing index order. Remerging only \emph{removes} boundaries; it never adds them.

\begin{definition}[Demerge Reachability]
\label{supp:def:reachability}
Two vocabularies $\V$ and $\V' = \V \setminus S$ are \emph{demerge reachable} if, for every $x\in\A^*$,
\begin{enumerate}
\item[] $\tok(x;\V') = \Dem_S(\tok(x;\V))$ 
\end{enumerate}

\end{definition}

\begin{definition}[Exposure-closure]
\label{supp:def:exposure}

A removal set $S$ is \emph{exposure-closed} if, for every surviving merge $m_i \in \M \setminus S$, the firing set of $m_i$ remains unchanged on the reduced-vocabulary and full-vocabulary intermediate encodings:

\begin{equation}
\label{supp:eq:exposure-closed}
\fire_i(\ep_{i-1}) = \fire_i(\vec{e}_{i-1})
\quad\text{for all } m_i \in \M \setminus S \text{ and all } x \in \mathcal{A}^*,
\end{equation}
where $\vec{e}_{i-1}$ denotes the intermediate encoding under $\V$ after application of the first $i-1$ merges, and $\ep_{i-1}$ is the corresponding intermediate encoding under $\V' = \V \setminus S$.
\end{definition}

\begin{theorem}[Exposure-closure $\Leftrightarrow$ demerge reachability]
\label{supp:thm:exposure-closure-main}
Let $S$ be a well-formed removal set. Then:
\begin{align*}
  S \text{ is exposure}&\text{-closed} \quad\Leftrightarrow\quad \\
  &\V \text{ and } \V'=\V\setminus S \text{ are demerge reachable}.
\end{align*}
Proven in \cref{app:exposure-reachability}

\end{theorem}

\subsection{Algorithms}\label{app:algorithms}

\subsubsection{Exposure-Closed Forced-Deletion Set Algorithm}
\cref{alg:exposure-closure-deletion} details the process of finding the forced deletion set $\mathrm{RCH}(m)$, when deleting a merge $m$. ~\cref{proof:algo_to_exposure_closure} proves that this algorithm returns exposure closed reductions.

\begin{algorithm}[ht]
\caption{Exposure-Closed Forced-Deletion Set $\mathrm{RCH}(m)$}
\label{alg:exposure-closure-deletion}
\begin{algorithmic}[1]
\Require{Merge to delete $m$; ordered merge list $\M$, with $m_k=(t_k^L,t_k^R\to t_k)$}
\Ensure{Forced-deletion set $\mathrm{RCH}(m)$ (well-formed and exposure-closed)}
\State $S \gets \{m\}$; enqueue $m$
\While{queue is nonempty}
  \State dequeue $m_j=(t_j^L,t_j^R\to t_j)$
  \For{each later merge $m_i$ ($i>j$) with $m_i\notin S$}
    \If{$t_i^L = t_j$ \textbf{ or } $t_i^R = t_j$} \Comment{well-formed}
      \State add $m_i$ to $S$ and enqueue it
    \ElsIf{$t_i^L = t_j^R$ \textbf{ or } $t_i^R = t_j^L$} \Comment{exp-clos}
      \State add $m_i$ to $S$ and enqueue it
    \EndIf
  \EndFor
\EndWhile
\State \Return $S$
\end{algorithmic}
\end{algorithm}

\subsubsection{Reduced Space Forward Pass Algorithm}

\label{alg:reduced-fwd}

Given a reduced-space encoding $\ep=\tok(x;\V')$ of length $L'$, our aim is to compute the reduced-space next-token distributions $P_{\V'}(\cdot\mid\ep[:k])$ at \emph{all} $L'$ prefix positions, while only ever evaluating the model in the \emph{original} vocabulary $\V$. We split this into two steps. \Cref{alg:reduced-fwd-stack} obtains the original-space conditionals $P_{\V}(\cdot\mid\evecj{k})$ at every prefix using a \emph{single} original-space forward pass, made possible by exposure-closure (\cref{supp:thm:exposure-closure-main}); its correctness and $O(1)$-invocation cost are established in \cref{app:ctls_basics_efficiency}. \Cref{alg:reduced-fwd-coversum} then maps these to the reduced space through the cover-sum identity. The procedure generalizes the next-sub-token sampling of CTLS~\cite{phan2025cross} (their Algorithm~3) from a single autoregressive step to a single sweep that emits every prefix distribution of a fixed target sequence, as required for distillation.

\paragraph{Step 1: Stacked original-space forward pass.}
For each prefix $\ep[:k]$, let $\evecj{k}=\Rem_S(\ep[:k])$ be its re-encoding in the original space (remerge re-applies the deleted merges of $S$). Evaluating $P_{\V}(\cdot\mid\evecj{k})$ naively needs a separate forward pass per $k$. Exposure-closure removes this cost: by Lemma~\ref{lem:one-new-token}, each $\evecj{k}$ extends an \emph{earlier} re-encoding $\evecj{k'}$ ($k'<k$) by exactly one trailing token $t^{\text{new}}_k$. The prefixes therefore form a tree---node $k$ has parent $k'$ and carries the single new token $t^{\text{new}}_k$---which is packed into one sequence and run in a single forward pass (\cref{alg:reduced-fwd-stack}). Each node attends only to its ancestor chain, so the context at node $k$ is exactly $\evecj{k}$, and the row of output logits at node $k$ is $P_{\V}(\cdot\mid\evecj{k})$. Additionaly, the product of the conditionals along that chain is the prefix probability $\pi(k)=P_{\V}(\evecj{k})$. \Cref{alg:reduced-fwd-stack} returns both.

\begin{algorithm}[ht]
\caption{Stacked Original-Space Forward Pass}
\label{alg:reduced-fwd-stack}
\begin{algorithmic}[1]
\Require{Reduced encoding $\ep$ (length $L'$); removal set $S$; model $P_{\V}$}
\Ensure{Conditionals $P_{\V}(\cdot\mid\evecj{k})$ and prefix probabilities $\pi(k){=}P_{\V}(\evecj{k})$, $k=0,\dots,L'$ ($\evecj{0}$ the initial context)}
\For{$k = 1$ to $L'$}
  \State $\evecj{k} \gets \Rem_S(\ep[:k])$ \Comment{remerge prefix to original space}
  \State pick $k'<k$ with $\evecj{k}=\evecj{k'}\oplus t^{\text{new}}_k$ \Comment{Lemma~\ref{lem:one-new-token}}
  \State $\mathrm{tok}[k]\gets t^{\text{new}}_k$;\ \ $\mathrm{par}[k]\gets k'$;\ \ $\mathrm{pos}[k]\gets \mathrm{pos}[k']+1$
\EndFor
\State pack $(\mathrm{tok}[k])_{k=1}^{L'}$ into one sequence with positions $(\mathrm{pos}[k])_k$
\State build attention mask: node $k$ attends to its ancestor chain $\{\mathrm{par}^{\ast}(k)\}$ \Comment{context $=\evecj{k}$}
\State one forward pass of $P_{\V}$ over the packed sequence gives $P_{\V}(\cdot\mid\evecj{k})$ at every position $k$
\State $\pi(0)\gets 1$;\ \ $\pi(k)\gets\pi(\mathrm{par}[k])\cdot P_{\V}(t^{\text{new}}_k\mid\evecj{\mathrm{par}[k]})$ for $k=1,\dots,L'$ \Comment{$P_{\V}(\evecj{k})$ along ancestor chain}
\State \Return $\{P_{\V}(\cdot\mid\evecj{k})\}_{k=0}^{L'}$,\ \ $\{\pi(k)\}_{k=0}^{L'}$
\end{algorithmic}
\end{algorithm}

\paragraph{Step 2: Mapping to the reduced space via cover-sum.}
We restate the cover-sum identity of the main paper. A \emph{cover} of a reduced encoding $\ep$ is any canonical full-vocabulary encoding $\vec e$ such that re-tokenization of $\vec e$ under $\V'$ contains $\ep$ as a prefix; the set of all covers is $\mathcal{C}(\ep)$. The identity aggregates the model's probability over all covers:
\begin{equation}
\label{eq:coversum-supp}
  P_{\V'}(\ep) \;=\; \sum_{\vec e\,\in\,\mathcal{C}(\ep)} P_{\V}(\vec e),
\end{equation}
We apply it to every prefix $p=\ep[:k]$ and to its one-token extensions $p\cdot t'$, so the reduced next-token distribution is $P_{\V'}(t'\mid p)=P_{\V'}(p\cdot t')\,/\,P_{\V'}(p)$.

Passing from an original encoding to its reduced form can only \emph{split} tokens (demerge reachability, \cref{app:exposure-reachability}), never merge them, so every candidate cover $\vec e$ of $p\cdot t'$ must be of the form
\begin{equation}
\label{eq:cover-form}
  \vec e=\evecj{k-j}\oplus T,\qquad j\ge 0,
\end{equation}
where $\evecj{k-j}=\Rem_S(\ep[:k{-}j])$ is the original space encoding of the reduced-space prefix $\ep[:k{-}j]$ and $T$ is a single trailing token. For $\vec e$ to cover $p\cdot t'$, the demerge of $T$ must continue to match the reduced space ground truth tokens and also  contain $t'$:
\begin{equation}
\label{eq:cover-cond}
  [\Dem_S(T)]_{1:m}=\ep[k{-}m{+}1:k],\qquad [\Dem_S(T)]_{m+1}=t' .
\end{equation}

Additionally $\vec e$ must be a valid original-space encoding, $\tok(\dec(\vec e);\V)=\vec e$ for it to be a valid cover.

The probability of the cover $\vec e$ factors as $P_{\V}(\vec e)=\pi(k{-}j)\,P_{\V}(T\mid\evecj{k-j})$, both of which are already pre-computed via \cref{alg:reduced-fwd-stack}.

Implementing this cover enumeration in increasing index order ($k=0 \to L'$) gives us the final \cref{alg:reduced-fwd-coversum}.

\begin{algorithm}[ht]
\caption{Reduced-Space Distribution via Cover-Sum}
\label{alg:reduced-fwd-coversum}
\begin{algorithmic}[1]
\Require{Target $\ep$ (length $L'$); conditionals $P_{\V}(\cdot\mid\evecj{k})$ and prefix probabilities $\pi(k){=}P_{\V}(\evecj{k})$ from \cref{alg:reduced-fwd-stack}}
\Ensure{Reduced-space distributions $P_{\V'}(\cdot\mid\ep[:k])$ for $k=1,\dots,L'$}
\State $u(k,t')\gets 0$ for all $k,t'$ \Comment{unnormalised mass for $P_{\V'}(\ep[:k]\cdot t')$}
\For{$k = 0$ to $L'$} \Comment{canonical prefix $\evecj{k}=\Rem_S(\ep[:k])$; $\evecj{0}$ the initial context}
  \ForAll{$T\in\V$} \Comment{candidate trailing token}
    \State $\vec e\gets\evecj{k}\oplus T$
    \If{$\tok(\dec(\vec e);\V)=\vec e$} \Comment{valid original-space encoding; else skip}
      \State $d\gets\Dem_S(T)$;\ \ $m\gets\pi(k)\,P_{\V}(T\mid\evecj{k})$;\ \ $j\gets 0$ \Comment{cover mass $P_{\V}(\vec e)$}
      \While{$j<|d|$ \textbf{ and } $k{+}j\le L'$ \textbf{ and } $d_{1:j}=\ep[k{+}1:k{+}j]$}
        \State $u(k{+}j,\ d_{j+1})\mathrel{+}= m$ \Comment{$\vec e$ is a cover of $\ep[:k{+}j]\cdot d_{j+1}$}
        \State $j\gets j+1$
      \EndWhile
    \EndIf
  \EndFor
\EndFor
\For{$k = 1$ to $L'$}
  \State $P_{\V'}(\cdot\mid\ep[:k])\gets u(k,\cdot)\,/\,\textstyle\sum_{t'} u(k,t')$
\EndFor
\State \Return $\{P_{\V'}(\cdot\mid\ep[:k])\}_{k=1}^{L'}$
\end{algorithmic}
\end{algorithm}

\paragraph{Efficient execution.} Naively executing \cref{alg:reduced-fwd-coversum} reads each conditional $P_{\V}(T\mid\evecj{k})$ individually from GPU memory---many scattered accesses through an expensive loop. Instead, we run the loop only to compute the dependency indices into $u(k,t')$, and then transfer the probabilities from $P_{\V}$ into $u$ in a single scatter operation.

\section{Proofs and Analysis}

\subsection{Exposure-Closure and Demerge Reachability}
\label{app:exposure-reachability}

This appendix proves that exposure-closure is both necessary and sufficient for merge/demerge reachability (Definition~\ref{supp:def:reachability}): two vocabularies are reachable iff their removal set is exposure-closed.

%\vspace{-0.3cm}
\paragraph{Setup.}
We follow the notation of Background and Theory Sections of the main paper. Let $\M=(m_1,\dots,m_M)$ be the ordered merge list with $m_i:(t_i^L,t_i^R)\mapsto t_i$, let $S\subseteq\M$ be a well-formed, exposure-closed removal set, and let $\V'=\V\setminus S$ be the reduced vocabulary.\\
We repeatedly use the demerge-boundary identity (Eq.~\eqref{supp:eq:dem-boundaries}):
\begin{equation}
\label{eq:demb}
  B\bigl(\Dem_S(\vec e)\bigr)\;=\;B(\vec e)\,\cup\,I_S(\vec e),
\end{equation}
$I_S(\vec e)$ is the set of boundaries interior to the deleted tokens of $\vec e$.

\begin{lemma}[Surviving merges have surviving constituents]
\label{lem:constituents}
If $S$ is well-formed and $m_i\notin S$, then neither constituent of $m_i$ is a deleted
token: $t_i^{L},t_i^{R}\notin S$.
\end{lemma}

\begin{proof}
If $t_i^{L}$ were a deleted token, its forming merge $m_\ell$ ($\ell<i$) would lie in $S$;
since $m_i$ uses $t_i^{L}=t_\ell$ as a constituent and $i>\ell$, well-formedness
(Definition \ref{supp:def:wf}) would force $m_i\in S$, a contradiction. The same argument
applies to $t_i^{R}$.
\end{proof}

\subsubsection{Sufficiency: Exposure-Closure $\Rightarrow$ Demerge Reachability}
\label{app:from-closure}
We show that an exposure-closed removal set makes the reduced encoding the exact demerge of the full encoding, by induction along the merge chain.

\begin{theorem}[Exposure-closure $\Rightarrow$ demerge reachability]
\label{thm:exposure-implies-reachability}
Let $S\subseteq\M$ be well-formed and exposure-closed, and $\V'=\V\setminus S$. Then for
every byte string $x\in\A^*$,
\[
  \tok(x;\V')\;=\;\Dem_S\bigl(\tok(x;\V)\bigr),
\]

% TODO : Remove ? In particular $\tok(x;\V')$ is a
% refinement of $\tok(x;\Vt)$.
\end{theorem}

\begin{proof}
Fix $x$, and let $\vec e_i$ denote the intermediate encoding under $\V$ after the first $i$ merges and $\ep_i$ the intermediate encoding under $\V'$ obtained by applying the surviving merges ($\M\setminus S$) of index at most $i$; thus $\vec e_M=\tok(x;\V)$ and $\ep_M=\tok(x;\V')$. We prove the invariant
\begin{equation}
\label{eq:invariant}
  \ep_i\;=\;\Dem_S(\vec e_i)\qquad\text{for all } i=0,1,\dots,M,
\end{equation}
the case $i=M$ is the claim.

\emph{Base case.}
$\ep_0=\vec e_0$ is the byte sequence and contains no deleted token, so
$\Dem_S(\vec e_0)=\vec e_0=\ep_0$.

\emph{Inductive step.}
Assume $\ep_{i-1}=\Dem_S(\vec e_{i-1})$.
\\ By \eqref{eq:demb},
\begin{equation}
\label{eq:ih-boundaries}
  B(\ep_{i-1})\;=\;B(\vec e_{i-1})\cup I,
  \qquad I:=I_S(\vec e_{i-1}),
\end{equation}
and every point of $I$ is interior to an occurrence of a deleted token in $\vec e_{i-1}$.

\emph{Case 1: $m_i\in S$.} Here $\ep_i=\ep_{i-1}$. The merge $m_i$ turns
$\vec e_{i-1}$ into $\vec e_i$ by replacing certain adjacent pairs $(t_i^{L},t_i^{R})$ by
$t_i$; these are the only occurrences of $t_i$ in $\vec e_i$, because $\vec e_{i-1}$ (built
from merges of index $<i$) contains no $t_i$. Since $t_i$ has index $i$ and is deleted, the
first sweep of $\Dem_S$ on $\vec e_i$ expands exactly these $t_i$ back into
$(t_i^{L},t_i^{R})$, i.e.\ it inverts $\mathrm{merge}_i$ and recovers $\vec e_{i-1}$. The
remaining deleted tokens all have index $<i$, so $\Dem_S$ continues identically to its
action on $\vec e_{i-1}$. Therefore, using the induction hypothesis,
\[
  \Dem_S(\vec e_i)=\Dem_S(\vec e_{i-1})=\ep_{i-1}=\ep_i.
\]

\noindent\emph{Case 2: $m_i\notin S$.} Here $\vec e_i=\mathrm{merge}_i(\vec e_{i-1})$ and
$\ep_i=\mathrm{merge}_i(\ep_{i-1})$. Write $f:=\fire_i(\vec e_{i-1})$ and
$f':=\fire_i(\ep_{i-1})$. Since $m_i\notin S$, and by the induction hypothesis, we have $\ep_{i-1}=\Dem_S(\vec e_{i-1})$,
by exposure-closure (Definition~\ref{supp:def:exposure}) we have $f=f'$ directly.

The surviving merge $m_i$ consumes and produces only non-deleted tokens, so the deleted-token occurrences in $\vec e_i$ are exactly those in $\vec e_{i-1}$; hence
\begin{equation}
\label{eq:I-unchanged}
  I_S(\vec e_i)=I \qquad (I := I_S(\vec e_{i-1})).
\end{equation}
Moreover, each boundary in $f$ separates two non-deleted tokens, whereas every point of $I$ lies interior to a deleted token, so the two sets are disjoint:
\begin{equation}
\label{eq:disjoint}
  f\cap I=\varnothing.
\end{equation}

We now compute the boundary set on each side step by step. For the demerged full encoding,
\begin{align*}
  B\bigl(\Dem_S(\vec e_i)\bigr)
   &= B(\vec e_i)\cup I_S(\vec e_i)
   && \text{[by \eqref{eq:demb}]}\\
   &= B(\vec e_i)\cup I
   && \text{[by \eqref{eq:I-unchanged}]}\\
   &= \bigl(B(\vec e_{i-1})\setminus f\bigr)\cup I
   && \text{[as } B(\vec e_i)=B(\vec e_{i-1})\setminus f \text{]}\\
   &= \bigl(B(\vec e_{i-1})\cup I\bigr)\setminus f
   && \text{[by \eqref{eq:disjoint}].}
\end{align*}
For the reduced encoding,
\begin{align*}
  B(\ep_i)
   &= B(\ep_{i-1})\setminus f'
   && \text{[}m_i\text{ fires in the reduced chain]}\\
   &= B(\ep_{i-1})\setminus f
   && \text{[as } f'=f \text{]}\\
   &= \bigl(B(\vec e_{i-1})\cup I\bigr)\setminus f
   && \text{[by \eqref{eq:ih-boundaries}].}
\end{align*}
The two boundary sets coincide. Since $\Dem_S(\vec e_i)$ and $\ep_i$ are encodings of the same bytes over $\V'$, equal boundary sets force equal token sequences: $\ep_i=\Dem_S(\vec e_i)$.

This closes the induction and proves the sufficiency direction.
\end{proof}

\subsubsection{Necessity: Demerge Reachability $\Rightarrow$ Exposure-Closure}
\label{app:from-reachability}
Conversely, if the removal set is \emph{not} exposure-closed we show that demerge reachability is also violated. We prove that a byte string exists on which the reduced encoding is not the demerge of the full one. We first record a boundary-level criterion for demerge reachability, then introduce exposure witness, and finally prove the necessity direction using these.

\begin{lemma}[Boundary criterion for demerge reachability]
\label{lem:boundary-criterion}
For every byte string $x$, demerge reachability holds for $x$ if and only if
\[
  B\bigl(\tok(x;\V')\bigr)\;=\;B(\vec e_M)\,\cup\,I_S(\vec e_M),
  \qquad \vec e_M=\tok(x;\V).
\]
In particular, if there exists a boundary $q$ with $q\in B(\vec e_M)\cup I_S(\vec e_M)$ but $q\notin B(\tok(x;\V'))$, then demerge reachability fails for $x$.
\end{lemma}
\begin{proof}
By \eqref{supp:eq:dem-boundaries}, $B(\Dem_S(\vec e_M))=B(\vec e_M)\cup I_S(\vec e_M)$. Both
$\tok(x;\V')$ and $\Dem_S(\vec e_M)$ are encodings of the same byte string $x$ over
$\V'$; two encodings over a fixed vocabulary are equal if and only if their boundary
sets are equal. Hence demerge reachability holds iff the boundary sets coincide.
\end{proof}

\begin{lemma}[Exposure witness]
\label{lem:exposure-witness}
Let $S$ be well-formed and \emph{not} exposure-closed. Then there exist a byte string
$x$, a surviving merge $m_i\notin S$ (of smallest such index), a deleted merge
$m_j\in S$ with $j<i$, and a boundary $q$, such that:
\begin{enumerate}
\item[(a)] $\ep_{i-1}=\Dem_S(\vec e_{i-1})$;
\item[(b)] $q\in\fire_i(\ep_{i-1})\setminus\fire_i(\vec e_{i-1})$ --- $m_i$ fires at $q$
      in the reduced chain but not the full chain, with flanking tokens $t_i^L,t_i^R$;
\item[(c)] the firing at $q$ is created by exposing a constituent of $t_j$: namely
      $t_j^R=t_i^L$ or $t_j^L=t_i^R$.
\end{enumerate}
\end{lemma}

\begin{proof}
Since $S$ is not exposure-closed, by Definition~\ref{supp:def:exposure} there is a surviving merge $m_i\notin S$ and a byte string $x$ with $\fire_i(\ep_{i-1})\neq\fire_i(\vec e_{i-1})$; choose $i$ smallest. By minimality, exposure-closure holds at every index $<i$ for this $x$, so the induction of Theorem~\ref{thm:exposure-implies-reachability} applies through step $i-1$ and gives (a), $\ep_{i-1}=\Dem_S(\vec e_{i-1})$.

We now show $\fire_i(\ep_{i-1})\setminus\fire_i(\vec e_{i-1})\neq\varnothing$,
the core of (b).

\emph{Case 1 : $t_i^L\neq t_i^R$} : By Lemma~\ref{lem:constituents}, $t_i^L,t_i^R\notin S$, so demerging never splits them; hence every adjacent pair $(t_i^L,t_i^R)$ of $\vec e_{i-1}$ remains adjacent at the same boundary in $\ep_{i-1}$.

In a left-to-right pass an adjacent $(t_i^L,t_i^R)$ pair can
fail to fire only if its left token was consumed as the \emph{right} element of the
preceding merge, which needs $t_i^R=t_i^L$---excluded. So every such adjacency fires in
either chain, and since all adjacencies of $\vec e_{i-1}$ survive into $\ep_{i-1}$ we get
$\fire_i(\vec e_{i-1})\subseteq\fire_i(\ep_{i-1})$. By assuming failure of exposure-closure, we had  $\fire_i(\ep_{i-1})\neq\fire_i(\vec e_{i-1})$, so we must have $\fire_i(\ep_{i-1})\setminus\fire_i(\vec e_{i-1})\neq\varnothing$.

\emph{Case 2:  $t_i^L=t_i^R=a$} : By Lemma~\ref{lem:constituents}, Every adjacent $(a,a)$ pair of surviving tokens in $\vec{e}_{i-1}$ is preserved in $\ep_{i-1}$.

Consider any boundary $q$ in $\vec{e}_{i-1}$ where $m_i$ fires (i.e., where an adjacent $(a,a)$ pair exists). We show that if this boundary does NOT fire in $\ep_{i-1}$, then a NEW firing must appear elsewhere in $\ep_{i-1}$.

Suppose $q$ fires in $\vec{e}_{i-1}$ but does NOT fire in $\ep_{i-1}$. During the greedy left-to-right pass on $\ep_{i-1}$, the token $t_i^L = a$ at boundary $q$ must have been consumed as the \emph{right} element of the $i_{th}$ merge. Since $m_i$ only matches $(a,a)$ pairs, this means there is an $(a,a)$ pair immediately to the left of $q$ that fires in $\ep_{i-1}$. This left-hand $(a,a)$ pair did NOT exist in $\vec{e}_{i-1}$ (otherwise $m_i$ would have fired there too, by the greedy left-to-right property). This again implies that $\fire_i(\ep_{i-1})\setminus\fire_i(\vec e_{i-1})\neq\varnothing$. 

Note that in both the cases, the \textbf{extra} boundary $q$ between $t_i^L,t_i^R$ can happen only because of the demerge operator $\ep_{i-1}=\Dem_S(\vec e_{i-1})$. Consider the point during the application of demerge operator, where $t_i^L,t_i^R$ boundary appears for the first time. WLOG, let us assume $t_i^L$ exists and $t_i^R$ newly occurs as the result of a deleted token $t_j$ being demerged. $t_i^R$ must be the left constituent of $t_j$, $t_j^L=t_i^R$. Hence, either of the constituents $t_i^L,t_i^R$  appears as a result of applying demerge operation on a deletion token $t_j$. Either, $t_i^L=t_j^R$ or $t_i^R = t_j^L$ for this to happen. This proves (c)

% Note that in both the cases, the \textbf{extra} firing in $\ep_{i-1}$ at the boundary $q$ between $t_i^L,t_i^R$ can only occur if the tokens flanking the boundary $q$ in the reduced encoding differ from tokens flanking it in the original encoding. Moreover, all the differences between the original and reduced encodings occur due to token splitting via the demerge operator. 

\end{proof}

\begin{theorem}[Demerge reachability $\Rightarrow$ exposure-closure (necessity)]
\label{thm:reachability-implies-exposure}
Let $S\subseteq\M$ be well-formed. If $S$ is \emph{not} exposure-closed, then $\V$ and
$\V'=\V\setminus S$ are not demerge reachable: there exists $x\in\A^*$ with
$\tok(x;\V')\neq\Dem_S(\tok(x;\V))$.
\end{theorem}
\begin{proof}
We prove the contrapositive: assume $S$ is not exposure-closed. By
Lemma~\ref{lem:exposure-witness} there exists a byte string $x$, a surviving merge
$m_i\notin S$, a deleted merge $m_j\in S$ ($j<i$), and a boundary $q$ with
$\ep_{i-1}=\Dem_S(\vec e_{i-1})$, $q\in\fire_i(\ep_{i-1})\setminus\fire_i(\vec e_{i-1})$,
and (WLOG) $t_j^R=t_i^L$. In the reduced chain the split of $t_j$ exposes $t_i^L$, which
becomes adjacent to $t_i^R$ and lets $m_i$ fire at $q$.

\emph{$q$ is erased in the reduced encoding and never restored.} 

Since $q\in\fire_i(\ep_{i-1})$, the merge $m_i$ removes $q$ at step $i$ of the reduced
chain, and boundaries are only ever removed thereafter via the application of remaining surviving merges; hence $q\notin B(\tok(x;\V'))$.

\emph{$q$ is retained in the demerged full encoding.} : 
In $\vec e_{i-1}$ the deleted token $t_j$ occupies $q$ or spans across it, so $q$ is
interior to, or on the boundary of, a deleted token. By well-formedness any later merge
consuming $t_j$ is itself deleted, so $q$ remains interior to, or on the boundary of a
deleted token through step $M$: $q\in B(\vec e_M)\cup I_S(\vec e_M)=B(\Dem_S(\vec e_M))$.

Thus $q\in B(\Dem_S(\tok(x;\V)))\setminus B(\tok(x;\V'))$, so by the boundary criterion
(Lemma~\ref{lem:boundary-criterion}) demerge reachability fails for $x$:
$\tok(x;\V')\neq\Dem_S(\tok(x;\V))$.
\end{proof}

\begin{remark}[Intuition: why the condition is called "exposure-closure"]
\label{rem:operative}
The firing equality $f=f'$ in Theorem~\ref{thm:exposure-implies-reachability} (sufficiency) and its contrapositive in Theorem~\ref{thm:reachability-implies-exposure} (necessity) make the meaning of exposure-closure clear. When a merge $m_j$ is deleted, its constituent tokens become \emph{exposed} (standalone) during demerging. If a surviving merge $m_i$ could fire at these newly-exposed boundaries, the two encoding chains would diverge: the reduced chain would produce a token that straddled boundaries in the full chain, violating demerge reachability. To prevent this, the deletion set must be \emph{closed} under the exposure of constituents: any later merge $m_i$ that would fire at an exposed boundary must itself be deleted. The firing equality thus encodes this protective closure: exposed constituents are harmless precisely when the merges that would exploit them are also removed.
\end{remark}

\subsection{CTLS' Full-to-Subset Transfer Extends to Exposure-Closed Deletions}
\label{app:ctls_basics_theory}

CTLS~\cite[Section 3.2]{phan2025cross} introduces the concept of a \emph{relative alphabet}: a subset vocabulary that acts as an intermediate alphabet between a full vocabulary and byte-level. Its probability transfer machinery~\cite{phan2025exact} requires the reduced vocabulary $\V'$ to be a relative alphabet of $\V$, i.e.\ that the full-vocabulary encoding be recoverable from the reduced one by re-applying the deleted merges (\emph{remerge reachability}). Our characterization (Theorem~\ref{supp:thm:exposure-closure-main}) is stated in terms of \emph{demerge} reachability. This section closes the gap: we prove that remerge is the exact inverse of demerge on canonical encodings (Lemma~\ref{lem:rem-inverts-dem}), deduce that demerge reachability implies remerge reachability (Proposition~\ref{prop:remerge}), and conclude that any demerge-reachable/exposure-closed $\V'$ is a relative alphabet of $\V$ (Corollary~\ref{cor:relative-alphabet}), so CTLS's full-to-subset transfer applies. Note that even though we prove the applicability of CTLS full-to-subset transfer only to exposure-closed reductions, it directly extends to demerge-reachable reductions in light of Theorem~\ref{supp:thm:exposure-closure-main}.

Recall $\Dem_S$ splits the deleted tokens of a sequence, highest index first, and $\Rem_S$ re-applies the deleted merges $\{m_k:m_k\in S\}$ in increasing index order. An encoding $e$ over $\V$ is \emph{canonical} if $e=\tok(\dec(e);\V)$, i.e.\ it is the encoding its own byte string produces.

\begin{lemma}[Remerge inverts demerge]
\label{lem:rem-inverts-dem}
Let $S$ be a well-formed removal merge set and let $e$ be a canonical encoding over $\V$. Then
\[
  \Rem_S\bigl(\Dem_S(e)\bigr) = e.
\]
\end{lemma}

\begin{proof}
Let $m_k=(t_k^L,t_k^R)$ be an arbitrary deleted merge. We compare the state of the token sequence immediately before $m_k$ is processed during the original BPE encoding and during the remerge procedure.

In both processes, every merge with index smaller than $k$ has already been applied. The only difference is that, during the remerge process, the later surviving merges ($m_i: i>k \wedge m_i \notin S$) have also been applied, whereas during the original encoding process only previous merges ($m_j: j<i$) were applied. However, the later surviving merges have been applied only at their firing positions in the full encoding $e$. Hence, these extra tokens present in the remerge process cannot alter the firing pattern of $m_k$. i) They cannot create a new $t_k^L,t_k^R$ boundary since later tokens $t_i(i>k)$ can never be the constituent of $m_k$. ii) They cannot remove an existing $t_k^L,t_k^R$ boundary since the byte spans of the new tokens is guaranteed to be mutually exclusive to any $t_k^L,t_k^R$ adjacent pair. Therefore, during remerge $m_k$ fires at exactly the same token boundaries as in the original encoding. Consequently, the final token sequence is identical to the original canonical encoding.

\end{proof}

\begin{proposition}[Demerge reachability $\Rightarrow$ remerge reachability]
\label{prop:remerge}
Let $S$ be well-formed. If $\V$ and $\V'=\V\setminus S$ are demerge reachable, then for every $x\in\A^*$,
\[
  \Rem_S\bigl(\tok(x;\V')\bigr) = \tok(x;\V).
\]
\end{proposition}

\begin{proof}
By demerge reachability, $\tok(x;\V')=\Dem_S(\tok(x;\V))$. Applying $\Rem_S$ and using Lemma~\ref{lem:rem-inverts-dem} on the canonical encoding $\tok(x;\V)$,
\[
  \Rem_S\bigl(\tok(x;\V')\bigr)
  = \Rem_S\bigl(\Dem_S(\tok(x;\V))\bigr)
  = \tok(x;\V). \qedhere
\]
\end{proof}

\begin{corollary}[Exposure-closed reductions are relative alphabets]
\label{cor:relative-alphabet}
Let $S$ be well-formed and exposure-closed. Then $\V'=\V\setminus S$ is a relative alphabet of $\V$: reordering the merge list as $\V''=[\,\text{surviving merges of }\M\,]\,+\,[\,\text{deleted merges of }S\,]$ (both in their original relative order) yields a vocabulary with $\tok(x;\V'')=\tok(x;\V)$ for all $x$, in which $\V'\preceq\V''$ is a suffix-truncation. Consequently CTLS's full-to-subset cover-sum transfer applies to $\V'$.
\end{corollary}

\begin{proof}
The reordering is a valid BPE vocabulary: by Lemma~\ref{lem:constituents} every surviving merge has surviving constituents, so the surviving prefix is self-contained, and each deleted merge's constituents (surviving, or deleted of smaller index) are available once it is reached. Applying the surviving merges of $\V''$ to $x$ produces $\tok(x;\V')$ by definition of $\V'$; applying the deleted merges of $\V''$ then gives $\Rem_S(\tok(x;\V'))$, which equals $\tok(x;\V)$ by Theorem~\ref{supp:thm:exposure-closure-main} and Proposition~\ref{prop:remerge}. Hence $\tok(x;\V'')=\tok(x;\V)$ for all $x$, and $\V'$ consists of the first $|\M\setminus S|$ merges of $\V''$, i.e.\ a suffix-truncation---exactly the relative-alphabet setting of CTLS~\cite[Section 3.2]{phan2025cross}. Hence, full-to-subset probability transfer applies to all exposure-closed / demerge-reachable reductions of a vocabulary.
\end{proof}

\subsection{Forward Pass Efficiency (O(1) forward passes per sequence)}
\label{app:ctls_basics_efficiency}

This section establishes the correctness and $O(1)$ forward-pass cost of the reduced-space procedure (\cref{alg:reduced-fwd-stack,alg:reduced-fwd-coversum}): that \cref{alg:reduced-fwd-stack} obtains the original-space conditionals $P_{\V}(\cdot\mid\evecj{k})$ at \emph{every} reduced prefix with a \emph{single} original-space forward pass, after which \cref{alg:reduced-fwd-coversum} maps them to the reduced-space distributions $P_{\V'}(\cdot\mid\ep[:k])$, $k=1,\dots,L'$, with no further model evaluation. The enabling fact is structural: the original-space re-encodings $\evecj{k}=\Rem_S(\ep[:k])$ of the reduced prefixes form a \emph{prefix tree} in which each node adds exactly one token (Lemma~\ref{lem:one-new-token}), so the whole family fits in one packed sequence of length $L'$.

\begin{lemma}[One-new-token extension property]
\label{lem:one-new-token}
For each position $j \in [1, L']$ in the reduced sequence $\ep$, when retokenizing the byte prefix corresponding to the first $j$ reduced tokens ($\ep[:j]$) under the full vocabulary $\V$, the result is a full-vocabulary token sequence $\evecj{j}$ that extends a previously computed sequence $\evecj{j-k_j}$ by exactly one new rightmost token $t_j^{\text{new}}$:
\[
  \evecj{j} = \evecj{j-k_j} \oplus t_j^{\text{new}},
\]
where $k_j \geq 1$ is the number of consecutive reduced tokens ($\ep[j-k_j+1 : j]$) that merge under $\V$ to form $t_j^{\text{new}}$.
\end{lemma}

\begin{proof}
When we retokenize the reduced-encoding prefix $\ep[:j]$ (first $j$ reduced tokens) under the full vocabulary via remerging, the remerge operator applies deleted merges in increasing order, which fuses together some consecutive reduced tokens by removing the boundaries between them.

Examine the resulting full-vocabulary sequence $\evecj{j}$ and identify its rightmost (last) token $t_j^{\text{new}}$. This token is formed by merging together some number $k_j \geq 1$ of consecutive reduced tokens at the end: specifically, reduced tokens at positions $j-k_j+1, j-k_j+2, \ldots, j$. All the internal boundaries among these $k_j$ reduced tokens were removed (merged away) during remerging.

Now trace backward from position $j$ to find the position $j-k_j$ where the boundary between reduced tokens $j-k_j$ and $j-k_j+1$ was \emph{not} merged away. This boundary must have survived because if it had been merged, the full-vocabulary token containing the start of reduced token $j-k_j+1$ would extend leftward past this boundary and merge with preceding material—but by definition, $t_j^{\text{new}}$ is the rightmost token and spans only the $k_j$ consecutive reduced tokens at the end.

Since the boundary at position $j-k_j$ was preserved during remerging, the retokenization of the first $j-k_j$ reduced tokens (the byte prefix $[0, b_{j-k_j})$) is already complete and unchanged: it is exactly $\evecj{j-k_j}$. The rightmost token $t_j^{\text{new}}$ then extends from this boundary to the end of the prefix. Therefore:
\[
  \evecj{j} = \evecj{j-k_j} \oplus t_j^{\text{new}}.
\]
\end{proof}
\paragraph{One stacked forward pass.}
By Lemma~\ref{lem:one-new-token}, taking node $j$ to have parent $j-k_j$ organizes $\{\evecj{j}\}_{j=1}^{L'}$ as a rooted tree whose root-to-node path spells out $\evecj{j}$ and in which each node contributes exactly one token $t_j^{\text{new}}$. \Cref{alg:reduced-fwd-stack} packs these $L'$ tokens into a single sequence and gives each node the position and causal-attention mask of its ancestor chain, so the context seen at node $j$ is exactly $\evecj{j}$. A single forward pass over this length-$L'$ sequence therefore emits $P_{\V}(\cdot\mid\evecj{j})$ at every node at once, and the prefix probabilities $\pi(j)=P_{\V}(\evecj{j})$ follow as the product of conditionals along each ancestor chain. \Cref{alg:reduced-fwd-coversum} then converts these original-space quantities into the reduced-space distributions purely through the cover-sum identity~\cref{eq:coversum-supp}, calling the model no further.

\paragraph{Cost breakdown.}
The algorithm requires exactly \textbf{one forward pass invocation} of the model with increased sequence length $L'$. This O(1)-invocation-per-sequence result applies to all exposure-closed reductions (by Theorem~\ref{supp:thm:exposure-closure-main}), not just suffix-truncation, thus extending CTLS's full-to-subset efficiency to the broader class of interior deletions characterized by exposure-closure.

\subsection{Algorithm 1 maintains Exposure Closure}\label{app:alg1-closure}
\label{proof:algo_to_exposure_closure}
Let $m$ be a merge to delete, and let $S$ be the set returned by \cref{alg:exposure-closure-deletion}, we then prove that $S$ is exposure-closed.
\begin{proof}
We prove the contrapositive: if $S$ is not exposure-closed, it cannot be the algorithm's
output. Suppose the returned set $S$ is not exposure-closed. By
Lemma~\ref{lem:exposure-witness} there are a surviving merge $m_i\notin S$ and a deleted
merge $m_j\in S$ with $j<i$ and (WLOG) $t_j^R=t_i^L$.

Every merge placed in $S$ is enqueued and later dequeued. When $m_j$ is dequeued, the
algorithm scans all later merges $m_k$ ($k>j$); for $m_i$ (with $i>j$) the exposure test
on line~7 holds---$t_i^L=t_j^R$ (or, in the mirror case, $t_i^R=t_j^L$)---so $m_i$ is
added to $S$. This contradicts $m_i\notin S$. Hence the returned $S$ is exposure-closed.
\end{proof}

%% file: sections/appendix.tex
% \section{Experimental Details}
% \label{app:exp-details}

\section{Reproducibility}\label{app:reproducibility}

In this section, we present the details needed to replicate the Gemma4-E2B $\to$ Qwen3.5-0.8B results provided in the main paper. Settings for the additional teacher--student pairs (\cref{sec:additional-results}) are given in \appref{app:additional-results}.

\tabDataMix

\subsection{Data Generation: Varied and Knowledge-Distillation-Rich Completions}
\label{app:datagen}

For the Gemma4-E2B $\to$ Qwen3.5-0.8B experiments, we generate multilingual knowledge-distillation (KD) data by sampling from the Aya dataset and creating diverse completions from Gemma-4-E2B-it. This process yields a total of 225,000 prompt-completion pairs (25,000 prompts $\times$ 9 completions each) distributed across 11 languages.

\subsubsection{Language Selection and Sampling Strategy}

We sample 25,000 prompts from the Aya dataset~\cite{singh2024aya} across 11  languages according to the language distribution specified in \cref{tab:data-mix}:
\begin{itemize}
    \item \textbf{Indo-Aryan:} Bengali, Gujarati, Hindi, Marathi, Nepali, Punjabi
    \item \textbf{Dravidian:} Kannada, Malayalam, Tamil, Telugu
    \item \textbf{Sino-Tibetan:} Burmese
\end{itemize}

\subsubsection{Completion Generation Strategy}

We generate 225,000 completions (9 per prompt) across 11 languages sourced from Aya and teacher-generated via Gemma-4-E2B-it.

\paragraph{Base Generations (5 completions):}
We generate 5 varied completions per prompt using different sampling hyperparameters to capture surface-level output diversity:
\begin{itemize}
    \item \textbf{Config 1:} $T=0.7$, $p=0.90$, $k=40$, $\rho=1.0$
    \item \textbf{Config 2:} $T=1.0$, $p=0.95$, $k=64$, $\rho=1.0$
    \item \textbf{Config 3:} $T=1.2$, $p=0.98$, $k=100$, $\rho=1.05$
    \item \textbf{Config 4:} $T=0.5$, $p=0.85$, $k=30$, $\rho=1.0$
    \item \textbf{Config 5:} $T=1.5$, $p=0.99$, $k=128$, $\rho=1.1$
\end{itemize}
where $T$ denotes temperature, $p$ is top-$p$ (nucleus sampling), $k$ is top-$k$, and $\rho$ is repetition penalty. These configurations produce outputs suitable for standard causal language modeling (cross-entropy) training.

\paragraph{Knowledge-Distillation-Rich Generations (4 completions):}
To enhance KD value, we generate 4 additional completions using specialized system prompts that elicit longer, more explanatory responses with explicit reasoning:

\begin{enumerate}
    \item \textbf{Detailed Explanation} ($T=0.8$, max\_tokens=768):
        \newline System prompt directs the model to provide detailed step-by-step explanations of reasoning. Input includes native-script cue requesting elaboration.

    \item \textbf{Step-by-Step Reasoning} ($T=0.7$, max\_tokens=768):
        \newline System prompt instructs the model to break down answers into clear numbered steps. Native-script cue emphasizes methodical step-by-step approach.

    \item \textbf{Examples \& Elaboration} ($T=0.9$, max\_tokens=896):
        \newline System prompt requests comprehensive answers including direct response, detailed explanation, relevant examples, and related context. Input cue requests illustrative examples.

    \item \textbf{Chain-of-Thought} ($T=0.85$, max\_tokens=896):
        \newline System prompt directs explicit reasoning transparency: ``show your thought process openly.'' Input cue requests reasoning visibility.
\end{enumerate}

The input cues are appended to the user prompt in the \textbf{native script} of each language, ensuring linguistic consistency and stronger in-context instruction following. These KD-rich generations produce outputs with explicit reasoning paths, more valuable for knowledge distillation than simple CE training.

\subsection{Hyperparameters}
\label{app:hparams}

\tabHParams

\cref{tab:hparams} provides the hyperparameter details for the Gemma4-E2B $\to$ Qwen3.5-0.8B experiments. We use KD weight 0.6 and Softmax temperature 1.5 for trainings using ghost-token loss formulation (G-CTKD). For GOLD, we use KD weight 0.6. For ALM, we use ALM's outcome-chunk debiasing variant with chunk boundaries placed at whitespace pretoken boundaries along with the GradMag normalization. We search the LR for each model in the range $1\mathrm{e}{-5}$ to $1\mathrm{e}{-4}$.

\subsection{Evaluation Methodology: LLM-as-Judge on Aya Evaluation Suite}
\label{app:eval-methodology}

We evaluate the quality of generated completions using the Aya Evaluation Suite~\citep{singh2024aya} with an LLM-as-judge approach. This methodology has been established in prior work on multilingual language models~\citep{salamanca2026tinyayabridgingscale}.

\paragraph{Generation}

For each language, we generate completions using the evaluation-script-based batched generation with multi-GPU support. The generation process performs batched generations using standardized system prompt across all languages.

\paragraph{Evaluation via GPT-5.4-mini Judge}

Generated outputs are scored using an LLM-as-judge approach with GPT-5.4-mini as the evaluator. The judge scores each generated response on four quality criteria adapted from standard rubrics:
\begin{enumerate}
    \item \textbf{Instruction Following:} Adherence to the user's request and conformance to constraints specified in the original prompt (scale: 1--7)
    \item \textbf{Naturalness:} Fluency and grammatical correctness in the target language (scale: 1--7)
    \item \textbf{Coherence:} Logical structure, clear progression of ideas, and absence of logical jumps (scale: 1--7)
    \item \textbf{Accuracy:} Factual correctness and alignment with ground truth (scale: 1--7)
\end{enumerate}

Each criterion is evaluated on a 7-point Likert scale. The judge provides brief rationales (under 50 words) for each score, with the four criterion scores averaged to produce an overall sample-level score.

\subsubsection{Pairwise Win-Rate Evaluation}

To compare model quality directly, we conduct pairwise evaluations using Qwen3.6-35B-A3B as a judge. For each pair of models, the judge compares their outputs on the same prompt and produces a three-way classification:
\begin{itemize}
    \item \textbf{Left wins:} The left model's output is superior
    \item \textbf{Tie:} Both outputs are of similar quality
    \item \textbf{Right wins:} The right model's output is superior
\end{itemize}

To eliminate position bias, we evaluate each pair in both orientations: (A vs. B) and (B vs. A). Results are then normalized to report win rates relative to the model of interest (e.g., our reduced model), accounting for the evaluator's potential preference based on position.

For the Gemma4-E2B $\to$ Qwen3.5-0.8B experiments, we pool judgments across all 11 Indic languages in the evaluation suite. For each comparison pair, we compute the win rate as the percentage of prompts where the left model is judged superior, along with tie and loss rates, aggregated over all pooled language samples.

\section{Additional Results \& Analysis}

\subsection{Per-Language Alignment Increase}
\label{app:alignment-increase}

\cref{tab:alignment-increase} reports the per-language sequence alignment for the Gemma4 $\to$ Qwen3.5 pair before and after the `Alignment-Maximizing Vocabulary Search', using both normalization-agnostic and normalization-aware matching (\cref{subsec:alignment_max}).

\tabAlignmentIncrease

\subsection{Additional Teacher--Student Pairs}
\label{app:additional-results}

This section provides the experimental settings and per-language results for the additional experiments in \cref{sec:additional-results}.

\subsubsection{Gemma4-E2B $\to$ Granite-4.0-1B-Base}

\paragraph{Data.} We follow the data-generation strategy of \appref{app:datagen}, sampling prompts from the Aya dataset~\cite{singh2024aya} in 10 languages: Arabic, Chinese, Dutch, French, German, Italian, Japanese, Korean, Portuguese and Spanish.

\paragraph{Training.} We train G-CTKD with KD weight $\lambda=0.6$, KD temperature $T=1.2$, learning rate $3\mathrm{e}{-5}$ and a global batch size of 128; all other hyperparameters follow \cref{tab:hparams}.

\paragraph{Evaluation.} We evaluate on the 10 training languages of the Aya evaluation suite (2,150 prompts), scored by the GPT-5.4-mini judge using the rubric in \appref{app:eval-methodology}. The reported score is the average over the 10 languages.

\paragraph{Results.} \cref{tab:granite-alignment} reports the per-language alignment increase and \cref{tab:granite-scores} the per-language LLM-as-judge scores. The reduced tokenizers improve G-CTKD on every evaluation language.

\tabGraniteAlignment
\tabGraniteScores

\subsubsection{Gemma4-12B $\to$ Qwen3.5-4B}

This experiment uses exactly the same settings as the Gemma4-E2B $\to$ Qwen3.5-0.8B experiment (\cref{sec:main-results} and \appref{app:reproducibility}), with Gemma4-12B as the teacher and Qwen3.5-4B as the student. The sequence alignment increase is therefore identical to that of the Gemma4-E2B $\to$ Qwen3.5-0.8B pair (\cref{tab:alignment-increase}). \cref{tab:12b-scores} reports the per-language LLM-as-judge scores. The reduced tokenizers improve G-CTKD on all eleven languages.

\tabTwelveBScores

\subsection{Gradient Equivalence under Extreme Reduction}\label{app:grad-extreme}

This lossless guarantee of exposure closed reductions extends throughout the backward pass: \cref{tab:gradient-match} shows that gradients of the cross-entropy loss computed through the Qwen3.5-0.8B models' reduced vocabulary $\V'$ remain virtually indistinguishable from those through the original vocabulary $\V$ (cosine similarity $> 0.999$, norm difference $< 0.5\%$), even when 80\% of the merges are deleted.

\tabGradientMatch

\subsection{Exhaustive Hyperparameter Search for Approximate Likelihood Matching}
\label{app:alm-search}

To ensure Approximate Likelihood Matching (ALM)~\citep{minixhoferuniversal} is a maximally competitive baseline, we conducted an exhaustive search across all design axes exposed by the method, training and evaluating 29 configurations in total. \cref{tab:alm-search} summarizes the full search space; the following subsections detail findings from each axis.

\begin{table}[tb]
\centering
\small
\begin{tabular}{lllc}
\toprule
\textbf{Axis} & \textbf{Settings Swept} & \textbf{Best Setting} & \textbf{Score} \\
\midrule
Chunk strategy & plain / +deb / +deb+space & +deb+space & 2.54 \\
\quad—plain & LR $\in \{3\text{e-}5, \ldots, 5\text{e-}4\}$ & LR $3\text{e-}4$ & 2.15 \\
\quad—+deb & LR $1\text{e-}4$ & — & 1.44 \\
ALM temperature $\tau$ & $\{1, 5, 25, 100\}$ & $\tau = 1$ & 2.54 \\
Learning rate & $\{1\text{e-}5, \ldots, 5\text{e-}4\}$ (10 values) & $1\text{e-}4$ & 2.54 \\
GradMag & on / off & on, LR $3\text{e-}5$ & 2.79 \\
\bottomrule
\end{tabular}
\caption{Exhaustive ALM hyperparameter search. Across 29 configurations spanning all four design axes (5 plain + 1 +deb + 17 +deb+space with $\tau \times$ LR combinations + 6 +deb+space+GradMag), the best ALM setting achieves an LLM-as-judge score of 2.79.}
\label{tab:alm-search}
\end{table}

\subsubsection{Chunk-Selection Strategy}

ALM aligns teacher and student via chunked sequence alignment with optional outcome-chunk debiasing and space-delimited chunking~\citep{minixhoferuniversal}. We evaluated all three strategies. Plain ALM plateaus at an LLM-as-judge score of 2.15 (best learning rate 3e-4). Outcome-chunk debiasing without space-delimited chunk boundaries is actively harmful, collapsing to 1.44—below the untrained baseline—because the debiasing mechanism misaligns without proper chunk boundaries. Adding space-delimited chunking (+deb+space) recovers performance and surpasses plain ALM, reaching 2.54 and serving as the strongest strategy at every comparable setting. Accordingly, we retained +deb+space for subsequent sweeps.

\subsubsection{ALM Temperature $\tau$}

For the +deb+space configuration, we swept the likelihood-matching temperature $\tau \in \{1, 5, 25, 100\}$~\citep{minixhoferuniversal} across each learning rate. Sharper target distributions improve alignment: $\tau=1$ is optimal at 2.54 (LR 1e-4), while the highest temperature $\tau=100$ is uniformly worst at 2.33 (LR 1e-4) and 2.16 (LR 3e-5), leaving approximately 0.2 points relative to the optimal $\tau=1$ setting.

\subsubsection{Learning Rate}

We searched the learning rate over the range [1e-5, 5e-4] spanning ten logarithmic steps. Without GradMag, the +deb+space configuration peaks at LR 1e-4 with a score of 2.54 and degrades sharply at 5e-4 (1.89), indicating a narrow optimal window.

\subsubsection{GradMag Gradient Balancing}

GradMag~\citep{minixhoferuniversal} rescales each loss term by the inverse of its gradient norm, allowing the ALM and cross-entropy terms to contribute equally to the optimization step. Applying GradMag to +deb+space and re-sweeping the learning rate yields the best ALM configuration overall: 2.79 (LR 3e-5), a +0.25 improvement over the best non-GradMag setting (2.54). Notably, GradMag inverts the learning rate preference, favoring lower rates and becoming harmful at higher rates (2.27 at 8e-5), consistent with it down-weighting ALM's already-dominant gradient signal against the cross-entropy loss.

\subsection{Alignment Maximizing Vocabulary Search Details}
In this section, we provide the implementation details along with detailed per-round results for the alignment maximization algorithm runs for all three model pairs reported in the main paper. 

\paragraph{Hardware and the role of GPUs.}
\label{app:search-hardware}

The search uses two hardware tiers. The per-merge reward $r_m$ and cost $c_m$ are estimated over the corpus by tokenizing each sample with both tokenizers, computing byte-span alignment, and simulating every merge's demerge; this is data-parallel oversamples and runs across all 128 CPU cores. The greedy inner loop, however, must recompute the accumulated reward $\mathrm{rew}(m)=\sum_{m'\in\mathrm{RCH}(m)} r_{m'}$and cost over the forced-deletion set of \emph{every} surviving candidate merge after\emph{each} deletion. We express this as a single sparse matrix--vector product between the transitive-closure reachability matrix $R\in\{0,1\}^{|\V|\times|\V|}$($R_{m,m'}=1$ iff $m'\in\mathrm{RCH}(m)$) and the reward/cost vectors. With vocabularies of $\sim\!250$k merges, $R$ has over $10^{10}$ potential entries and is recomputed hundreds of times per round across tens of rounds---intractable on CPU. We therefore keep $R$ resident on GPU as sparse chunks and evaluate the product there.Since $R$ exceeds a single GPU's memory, we shard it across two GPUs per tokenizer and keep both the teacher's and student's matrices resident simultaneously (avoiding reloads across alternating rounds), for a total of 4 H100 GPUs.

\paragraph{Per-round results.}
Tables~\ref{app:tab:search-gemma-phi}--\ref{app:tab:search-qwen-phi} report the full per-round trajectories for the three model pairs: which tokenizer is reduced each round, the resulting token-count growth, and the student-referenced sequence alignment. As reported in the main paper, we run the alignment maximizing algorithm using 400 samples from each language. The reported per-round alignment numbers are on this equal-weighted aya subset averaged token-wise. The numbers reported in the main paper (\cref{tab:alignment-matrix}) differ from these as they are reported as per-language averages (rather than per-token).

\input{sections/search_perround_tables}

\subsection{Canonicalizing SentencePiece Merges}

Our alignment-maximizing search requires a \emph{canonical} BPE merge list—an ordered sequence where each token is produced by exactly one merge, making $\mathrm{RCH}(m)$ and exposure-closure well-defined. Qwen's byte-level BPE tokenizer satisfies this directly, but Gemma's SentencePiece model does not: converting to Hugging Face BPE produces a merge for every split point in the vocabulary, inflating the list from ~236k to 514,906 merges. Consequently, 67.8\% of tokens are produced by multiple merges (up to 30), making ``the merge that formed $t$'' ambiguous.

We recover canonicity by replaying greedy BPE on each token's character string and designating the final merge—the one combining the last two pieces—as its canonical merge. This reduces Gemma's list to 236,335 merges (exactly one per token), matching the algorithm's requirements.

%% file: sections/search_perround_tables.tex
% Auto-generated per-round alignment-maximization tables (appendix).

\begin{table}[H]\centering\small\setlength{\tabcolsep}{4pt}
\caption{Per-round alignment maximization for \textbf{Gemma4$\to$Phi4} (student = Phi4; even rounds reduce Gemma4, odd reduce Phi4). Token counts in thousands (K); align\% is w.r.t.\ the student tokenizer. Converged after round 28.}
\label{app:tab:search-gemma-phi}
\begin{tabular}{rlcrrrr}
\toprule
Round & Reduces & Reduced (K) & Fixed (K) & Aligned (K) & Align\% & Cum.\ merges \\
\midrule
Orig & -- & 1213 & 2482 & 497 & 20.02 & 0 \\
0 & Gemma & $1213\!\to\!1274$ & 2482 & 592 & 23.87 & 98 \\
1 & Phi & $2482\!\to\!2519$ & 1274 & 634 & 25.16 & 3{,}574 \\
2 & Gemma & $1274\!\to\!1338$ & 2519 & 716 & 28.45 & 1{,}209 \\
3 & Phi & $2519\!\to\!2528$ & 1338 & 727 & 28.77 & 10{,}574 \\
4 & Gemma & $1338\!\to\!1405$ & 2528 & 811 & 32.09 & 4{,}637 \\
5 & Phi & $2528\!\to\!2535$ & 1405 & 822 & 32.45 & 11{,}298 \\
6 & Gemma & $1405\!\to\!1475$ & 2535 & 898 & 35.43 & 12{,}137 \\
7 & Phi & $2535\!\to\!2540$ & 1475 & 905 & 35.63 & 12{,}123 \\
8 & Gemma & $1475\!\to\!1549$ & 2540 & 1005 & 39.57 & 12{,}441 \\
9 & Phi & $2540\!\to\!2541$ & 1549 & 1007 & 39.62 & 12{,}148 \\
10 & Gemma & $1549\!\to\!1626$ & 2541 & 1096 & 43.14 & 14{,}439 \\
11 & Phi & $2541\!\to\!2546$ & 1626 & 1104 & 43.35 & 35{,}740 \\
12 & Gemma & $1626\!\to\!1707$ & 2546 & 1203 & 47.26 & 19{,}649 \\
13 & Phi & $2546\!\to\!2546$ & 1707 & 1203 & 47.27 & 35{,}778 \\
14 & Gemma & $1707\!\to\!1793$ & 2546 & 1314 & 51.63 & 20{,}046 \\
15 & Phi & $2546\!\to\!2546$ & 1793 & 1314 & 51.63 & 35{,}778 \\
16 & Gemma & $1793\!\to\!1882$ & 2546 & 1387 & 54.49 & 27{,}003 \\
17 & Phi & $2546\!\to\!2558$ & 1882 & 1401 & 54.79 & 42{,}128 \\
18 & Gemma & $1882\!\to\!1977$ & 2558 & 1535 & 60.03 & 27{,}421 \\
19 & Phi & $2558\!\to\!2563$ & 1977 & 1545 & 60.30 & 42{,}306 \\
20 & Gemma & $1977\!\to\!2075$ & 2563 & 1701 & 66.38 & 27{,}575 \\
21 & Phi & $2563\!\to\!2565$ & 2075 & 1706 & 66.50 & 42{,}330 \\
22 & Gemma & $2075\!\to\!2179$ & 2565 & 1797 & 70.04 & 31{,}032 \\
23 & Phi & $2565\!\to\!2580$ & 2179 & 1818 & 70.48 & 42{,}869 \\
24 & Gemma & $2179\!\to\!2288$ & 2580 & 1968 & 76.30 & 31{,}330 \\
25 & Phi & $2580\!\to\!2582$ & 2288 & 1972 & 76.39 & 42{,}905 \\
26 & Gemma & $2288\!\to\!2381$ & 2582 & 2112 & 81.81 & 86{,}244 \\
27 & Phi & $2582\!\to\!2583$ & 2381 & 2114 & 81.85 & 45{,}666 \\
28 & Gemma & $2381\!\to\!2381$ & 2583 & 2114 & 81.85 & 86{,}245 \\
\bottomrule
\end{tabular}
\end{table}

% \vspace{2pt}\raggedright\footnotesize \emph{Source: equal-weighted aya (token-wise vs.\ language-wise averaging differs slightly from Table~\ref{tab:alignment-matrix}).}

\begin{table}[H]\centering\small\setlength{\tabcolsep}{4pt}
\caption{Per-round alignment maximization for \textbf{Gemma4$\to$Qwen3.5} (student = Qwen3.5; even rounds reduce Gemma4, odd reduce Qwen3.5). Converged after round 17.}
\label{app:tab:search-gemma-qwen}
\begin{tabular}{rlcrrrr}
\toprule
Round & Reduces & Reduced (K) & Fixed (K) & Aligned (K) & Align\% & Cum.\ merges \\
\midrule
Orig & -- & 1213 & 1860 & 684 & 36.75 & 0 \\
0 & Gemma & $1213\!\to\!1273$ & 1860 & 776 & 41.74 & 1{,}557 \\
1 & Qwen & $1860\!\to\!1866$ & 1274 & 784 & 42.02 & 6{,}994 \\
2 & Gemma & $1273\!\to\!1337$ & 1866 & 881 & 47.21 & 14{,}216 \\
3 & Qwen & $1866\!\to\!1866$ & 1337 & 881 & 47.21 & 7{,}138 \\
4 & Gemma & $1337\!\to\!1404$ & 1866 & 965 & 51.72 & 25{,}249 \\
5 & Qwen & $1866\!\to\!1872$ & 1404 & 972 & 51.92 & 7{,}213 \\
6 & Gemma & $1404\!\to\!1474$ & 1872 & 1080 & 57.68 & 28{,}138 \\
7 & Qwen & $1872\!\to\!1874$ & 1474 & 1083 & 57.77 & 7{,}224 \\
8 & Gemma & $1474\!\to\!1548$ & 1874 & 1186 & 63.28 & 32{,}260 \\
9 & Qwen & $1874\!\to\!1879$ & 1548 & 1193 & 63.52 & 7{,}273 \\
10 & Gemma & $1548\!\to\!1625$ & 1879 & 1318 & 70.19 & 33{,}198 \\
11 & Qwen & $1879\!\to\!1883$ & 1625 & 1325 & 70.39 & 7{,}284 \\
12 & Gemma & $1625\!\to\!1706$ & 1882 & 1449 & 77.01 & 34{,}171 \\
13 & Qwen & $1883\!\to\!1886$ & 1707 & 1456 & 77.20 & 7{,}307 \\
14 & Gemma & $1706\!\to\!1792$ & 1886 & 1602 & 84.95 & 36{,}560 \\
15 & Qwen & $1886\!\to\!1887$ & 1792 & 1603 & 84.98 & 7{,}379 \\
16 & Gemma & $1792\!\to\!1832$ & 1887 & 1674 & 88.73 & 67{,}653 \\
17 & Qwen & $1887\!\to\!1887$ & 1833 & 1674 & 88.73 & 7{,}507 \\
\bottomrule
\end{tabular}

\end{table}

\begin{table}[H]\centering\small\setlength{\tabcolsep}{4pt}
\caption{Per-round alignment maximization for \textbf{Qwen3.5$\to$Phi4} (student = Phi4; even rounds reduce Qwen3.5, odd reduce Phi4). Converged after round 15.}
\label{app:tab:search-qwen-phi}
\begin{tabular}{rlcrrrr}
\toprule
Round & Reduces & Reduced (K) & Fixed (K) & Aligned (K) & Align\% & Cum.\ merges \\
\midrule
Orig & -- & 1860 & 2482 & 1021 & 41.13 & 0 \\
0 & Qwen & $1860\!\to\!1953$ & 2482 & 1157 & 46.61 & 171 \\
1 & Phi & $2481\!\to\!2605$ & 1953 & 1322 & 50.74 & 115{,}667 \\
2 & Qwen & $1953\!\to\!2051$ & 2606 & 1460 & 56.03 & 752 \\
3 & Phi & $2605\!\to\!2663$ & 2051 & 1555 & 58.38 & 120{,}139 \\
4 & Qwen & $2051\!\to\!2154$ & 2663 & 1699 & 63.81 & 2{,}410 \\
5 & Phi & $2663\!\to\!2676$ & 2153 & 1724 & 64.41 & 120{,}638 \\
6 & Qwen & $2154\!\to\!2261$ & 2677 & 1898 & 70.90 & 3{,}968 \\
7 & Phi & $2676\!\to\!2678$ & 2261 & 1902 & 71.00 & 120{,}711 \\
8 & Qwen & $2261\!\to\!2374$ & 2679 & 2061 & 76.94 & 4{,}496 \\
9 & Phi & $2677\!\to\!2685$ & 2373 & 2075 & 77.27 & 121{,}138 \\
10 & Qwen & $2374\!\to\!2493$ & 2687 & 2268 & 84.41 & 9{,}290 \\
11 & Phi & $2685\!\to\!2689$ & 2491 & 2272 & 84.48 & 121{,}169 \\
12 & Qwen & $2493\!\to\!2618$ & 2691 & 2494 & 92.68 & 9{,}527 \\
13 & Phi & $2689\!\to\!2689$ & 2616 & 2492 & 92.68 & 121{,}169 \\
14 & Qwen & $2618\!\to\!2695$ & 2691 & 2627 & 97.63 & 108{,}873 \\
15 & Phi & $2688\!\to\!2691$ & 2693 & 2629 & 97.71 & 121{,}358 \\
\bottomrule
\end{tabular}

\end{table}